\PassOptionsToPackage{cleveref}{jmlrutils}
\PassOptionsToPackage{capitalise,nameinlink,noabbrev}{cleveref}
\documentclass[final]{alt2027} 
\usepackage{times}
\usepackage[T1]{fontenc}
\usepackage[utf8]{inputenc}
\usepackage{mathtools}
\usepackage{microtype}
\usepackage{booktabs,array}
\usepackage{enumitem}
\usepackage{needspace}
\hypersetup{
  pdftitle={The Cost of Replicability in Stochastic Bandits},
  pdfauthor={Rohan Deb, Arindam Banerjee},
  pdfsubject={The Cost of Replicability in Stochastic Bandits},
  pdfkeywords={replicability, stochastic bandits, regret, successive elimination},
  hidelinks
}

\crefname{theorem}{Theorem}{Theorems}
\crefname{lemma}{Lemma}{Lemmas}
\crefname{corollary}{Corollary}{Corollaries}
\crefname{proposition}{Proposition}{Propositions}
\crefname{definition}{Definition}{Definitions}
\crefname{section}{Section}{Sections}
\crefname{appendix}{Appendix}{Appendices}
\crefname{algocf}{Algorithm}{Algorithms}
\crefname{table}{Table}{Tables}
\Crefname{algocf}{Algorithm}{Algorithms}

\usepackage[dvipsnames,table]{xcolor}
\usepackage{algorithm}
\usepackage{algorithmic}
\usepackage{hyperref}

\makeatletter
\def\@email{\hfill\small\mdseries\upshape}
\renewcommand*{\Email}[1]{{\@email\href{mailto:#1}{\textcolor{blue}{#1}}}}
\makeatother

\makeatletter
\long\def\@makecaption#1#2{\vskip 10pt\setbox\@tempboxa\hbox{#1: #2}\ifdim\wd\@tempboxa>\hsize{\leftskip\z@\rightskip\z@\parfillskip\z@ plus 1fil\noindent#1: #2\par}\else\hbox to\hsize{\hfil\box\@tempboxa\hfil}\fi}

\renewcommand\ps@jmlrtps{%
  \let\@mkboth\@gobbletwo
  \def\@oddhead{}%
  \let\@evenhead\@oddhead
  \def\@oddfoot{\hfill\small\rmfamily\thepage\hfill}%
  \let\@evenfoot\@oddfoot}
\makeatother
\editor{} 

\usepackage{booktabs}

\hypersetup{
    colorlinks=true,       
    linkcolor=Red,         
    citecolor=blue,        
    filecolor=magenta,     
    urlcolor=Blue          
}

\title[The Cost of Replicability in Stochastic Bandits]
  {The Cost of Replicability in Stochastic Bandits}

\providecommand{\altauthor}[1]{\author{#1}}
\altauthor{%
  \Name{Rohan Deb} \Email{rd22@illinois.edu}\\
  \addr University of Illinois, Urbana Champaign
  \AND
  \Name{Arindam Banerjee} \Email{arindamb@illinois.edu}\\
  \addr University of Illinois, Urbana Champaign%
}

\begin{document}
\maketitle

\begin{abstract}

A bandit algorithm is $\rho$-replicable if two executions that share its random seed but observe independent rewards pull the same sequence of arms with probability at least $1-\rho$. Without replicability, instance-dependent regret is governed by $H_1=\sum_{i:\Delta_i>0}1/\Delta_i$, with no further dependence on the number of arms $K$; with replicability, the only known lower bound concerns two arms. We show that, in the worst case, replicability costs a factor of order $K$ beyond $H_1/\rho^2$, up to logarithmic factors. For sufficiently small $\rho$ and sufficiently long horizons, every $\rho$-replicable algorithm has an instance on which its regret is $\Omega(KH_1/(\rho^2\log K))$, and a joint elimination algorithm attains regret $\widetilde O(\rho^{-2}\sum_{j=2}^K j/\Delta_{(j)})\le\widetilde O(KH_1/\rho^2)$ on every instance, where $\Delta_{(2)}\le\dots\le\Delta_{(K)}$ are the sorted gaps; previous guarantees lose a factor of $K^2$. The lower bound builds on an anchored bound showing that replication costs add across arms: every $\rho$-replicable algorithm incurs regret $\Omega(\min\{H_1/\rho^2,T\Delta\})$ on some instance of a family whose gaps lie in $[\Delta,2\Delta]$, which also removes a logarithmic factor from the known two-arm bound. The algorithm also attains the minimax rate, up to logarithmic factors, on a family with a single isolated near-optimal arm.
\end{abstract}



\section{Introduction}\label{sec:intro}
A scientific result is replicable if repeating the study on new data from the same population leads to the same conclusions. Failures of replicability have been documented across the experimental sciences and in machine learning \citep{begley2012raise,baker2016reproducibility,pineau2021improving}. \citet{impagliazzo2022reproducibility} formalized replicability for randomized algorithms: an algorithm is \emph{$\rho$-replicable} if two runs on independent samples from the same distribution, using the same random seed, return the same output with probability at least $1-\rho$.

In this work, we study replicability in stochastic multi-armed bandits. In each of $T$ rounds, a bandit algorithm pulls one of $K$ arms and observes a fresh reward from that arm's unknown distribution. It chooses arms based on the rewards observed so far, which is essential for efficient exploration but makes its behavior sensitive to the data: a small difference in early rewards can change which arms are pulled later, and hence every subsequent observation \citep{komiyama2026replicability}. Replicability limits the probability that such differences cause two runs of the algorithm to diverge. Following \citet{esfandiari2023replicable}, a bandit algorithm with internal seed $U$ is \emph{$\rho$-replicable} if, on every instance, two executions that share $U$ but observe independent reward realizations satisfy \(\mathbb{P}\bigl(a^{(1)}_{1:T}=a^{(2)}_{1:T}\bigr)\ge 1-\rho,\) where $a^{(k)}_t$ is the arm pulled by execution $k$ in round $t$ and the probability is over $U$ and both reward realizations. Requiring the entire action sequence to agree, rather than only a final recommendation, makes the whole adaptive experiment reproducible.

Without replicability, UCB has expected regret $O(H_1\log T)$ on every instance with rewards in $[0,1]$, where $H_1=\sum_{i:\Delta_i>0}1/\Delta_i$ and $\Delta_i$ is the gap between the optimal mean and the mean of arm $i$ \citep{auer2002}. The number of arms $K$ enters this bound only through $H_1$. For replicable bandits, \citet{komiyama2026replicability} showed that every $\rho$-replicable algorithm incurs expected regret $\Omega\bigl(\min\{1/(\rho^2\Delta\log(1/(\rho\Delta))),\,T\Delta\}\bigr)$ on some two-armed Bernoulli instance with gap $\Delta$. Since $H_1=1/\Delta$ for two arms, this lower bound scales as $H_1/\rho^2$ up to a logarithmic factor for sufficiently long horizons. For $K$ arms, can a $\rho$-replicable algorithm attain regret $\widetilde O(H_1/\rho^2)$ on every instance with a unique optimal arm, or is an additional factor growing with $K$ necessary? \citet{esfandiari2023replicable} identified the optimal dependence on $K$ as an open question.

The best existing uniform regret bound is $\widetilde O(K^2H_1/\rho^2)$ (\cref{tab:comparison}). The phased elimination algorithm of \citet{esfandiari2023replicable} attains it by replicating each arm's elimination decision separately, so each decision receives a share $\rho/K$ of the replicability budget; since the sample cost of a replicable decision grows as the inverse square of its budget, this costs a factor $K^2$. The batched UCB algorithm of \citet{deb2026} has the same guarantee up to logarithmic factors. Replicable Explore-then-Commit (REC) \citep{komiyama2026replicability} samples all arms equally and commits once the empirical leader's lead exceeds a randomized threshold. Its regret $\widetilde O(H_{\mathrm E}/\rho^2)$, where $H_{\mathrm E}=\sum_{i:\Delta_i>0}\Delta_i/\Delta_{\min}^2$ and $\Delta_{\min}$ is the smallest positive gap, is of order $H_1/\rho^2$ when the gaps are comparable, but not when the best arm has a single close competitor. In such an \emph{isolated near pair}, one suboptimal arm has gap $\varepsilon$ and the other $K-2$ have gap $D\ge\varepsilon$, so $H_{\mathrm E}/H_1\ge D/\varepsilon$. Replicable Successive Elimination (RSE) \citep{komiyama2026replicability} achieves $\widetilde O(\min\{H_{\mathrm E},K^2H_1\}/\rho^2)$, which still carries the factor $K^2$ on an isolated near pair with $\varepsilon\le D/K^2$.

Our results answer this question in the negative and determine the worst-case dependence on $K$ up to logarithmic factors. The rate $\rho^{-2}H_1$ is necessary: on a family with comparable gaps, every $\rho$-replicable algorithm pays it, and REC attains it there. It is not achievable uniformly: on some instance, every $\rho$-replicable algorithm pays an additional factor of order $K/\log K$, beyond the $K-1$ terms already summed in $H_1$. A factor of order $K$ suffices: our algorithm has regret $\widetilde O(KH_1/\rho^2)$ on every instance with a unique optimal arm, improving the previous $K^2$.

\subsection{Our Contributions}
We write \(\mu=(\mu_1,\ldots,\mu_K)\) for the mean reward vector and omit the argument in \(H_1(\mu)\), \(H_{\mathrm E}(\mu)\), and \(H_{\mathrm J}(\mu)\) when the instance is clear.
\begin{enumerate}

\item \textbf{Replication Costs Add Across Arms.} For \(0<\rho<1/18\) and \(0<\Delta\le1/8\), every algorithm that is \(\rho\)-replicable on all Bernoulli instances incurs expected regret \[R_T(\mu)\ge c\min\Bigl\{\frac{H_1(\mu)}{\rho^2},\,T\Delta\Bigr\}\] on some \(\mu\) in a family \(\mathcal F_\Delta\) with positive gaps in \([\Delta,2\Delta]\), where \(c>0\) is a universal constant and \(H_1(\mu)\asymp(K-1)/\Delta\) (\cref{thm:lower}). The family consists of an \emph{anchor} instance and \(K-1\) alternatives, each of which raises a different suboptimal arm above the best arm. The two-arm argument shows only that one of two instances is costly, so applied arm by arm it may charge different instances. Our one-sided certificate shows that every arm's cost, \(\Omega(1/(\rho^2\Delta^2))\) pulls, is paid at the anchor, where the costs add. A sharper sensitivity bound also removes the factor \(\log(1/(\rho\Delta))\) from the two-arm lower bound.

\item \textbf{A Worst-Case Lower Bound Beyond \(H_1/\rho^2\).} There is a universal constant \(c>0\) such that, for \(\rho\le c\) and \(T\ge(K-1)^{5/2}/(c\rho^2)\), every algorithm that is \(\rho\)-replicable on all Bernoulli instances has an instance \(\mu\) with a unique optimal arm and means in \([3/8,5/8]\) on which \[R_T(\mu)>c\,\frac{K-1}{\rho^2\log K}\,H_1(\mu)\] (\cref{thm:lower-worst}). Unlike in \cref{thm:lower}, the hard gap profile depends on the algorithm. The proof varies all \(K-1\) gaps over a cube. Regret of order \(\rho^{-2}H_1\) throughout the cube would require the exploration of each arm to track its own gap, but along a fixed action sequence the rewards of different arms carry orthogonal information, which limits how strongly a replicable algorithm can respond to all \(K-1\) gaps at once.

\item \textbf{Joint Elimination with Rank-Weighted Regret.} We give a \(\rho\)-replicable successive-elimination algorithm with regret \begin{equation}\label{eq:intro-upper}R_T\le\widetilde O\Bigl(\frac{H_{\mathrm J}}{\rho^2}\Bigr)\le\widetilde O\Bigl(\frac{KH_1}{\rho^2}\Bigr),\qquad H_{\mathrm J}=\sum_{j=2}^{K}\frac{j}{\Delta_{(j)}},\end{equation} where \(0=\Delta_{(1)}<\Delta_{(2)}\le\cdots\le\Delta_{(K)}\) are the gaps in increasing order (\cref{thm:upper}). Instead of replicating each arm's elimination decision separately, it replicates the vector of all active arms' estimates once per phase with the estimator of \citet{hopkins2024}, which needs a factor \(m\) fewer samples than \(m\) separate replicable estimates. Since only arms with gap \(O(r)\) remain active at precision \(r\), the arm with the \(j\)-th smallest gap is weighted by its rank \(j\) rather than by a power of \(K\). Our contribution is the sequential use of this estimator and the analysis of the resulting adaptive allocation.

\end{enumerate}

\begin{table}[!t]
\centering
\small
\setlength{\tabcolsep}{4pt}
\renewcommand{\arraystretch}{1.25}
\begin{tabular}{@{}>{\raggedright\arraybackslash}p{0.2\textwidth}>{\raggedright\arraybackslash}p{0.17\textwidth}lcc@{}}
\toprule
Work & Approach & Regret & Uniform factor & Isolated near pair \\
\midrule
\citet{esfandiari2023replicable} & Batched elimination & \(\widetilde O(K^2H_1/\rho^2)\) & \(K^2\) & \(K^2/(\rho^2\varepsilon)\) \\
\citet{komiyama2026replicability} & Explore-then-commit & \(\widetilde O(H_{\mathrm E}/\rho^2)\) & unbounded & \(KD/(\rho^2\varepsilon^2)\) \\
\citet{komiyama2026replicability} & Successive elimination & \(\widetilde O(\min\{H_{\mathrm E},K^2H_1\}/\rho^2)\) & \(K^2\) & \(K^2/(\rho^2\varepsilon)\) \\
\citet{deb2026} & Batched optimism & \(\widetilde O(K^2H_1/\rho^2)\) & \(K^2\) & \(K^2/(\rho^2\varepsilon)\) \\
\rowcolor{blue!8}
\textbf{Ours} (\cref{thm:upper}) & Joint elimination & \(\widetilde O(H_{\mathrm J}/\rho^2)\) & \(K\) & \(1/(\rho^2\varepsilon)\) \\
\midrule
\citet{komiyama2026replicability} & Two-arm lower bound & \(\widetilde\Omega(1/(\rho^2\Delta))\), \(K=2\) & --- & --- \\
\rowcolor{blue!8}
\textbf{Ours} (\cref{thm:lower,prop:near}) & Common-anchor lower bound & \(\Omega(H_1/\rho^2)\) & \(\Omega(1)\) & \(1/(\rho^2\varepsilon)\) \\
\rowcolor{blue!8}
\textbf{Ours} (\cref{thm:lower-worst}) & Worst-case lower bound & \(\Omega(KH_1/(\rho^2\log K))\) & \(\Omega(K/\log K)\) & --- \\
\bottomrule
\end{tabular}
\caption{Instance-dependent guarantees for \(\rho\)-replicable \(K\)-armed bandits. Here \(H_1=\sum_{i:\Delta_i>0}1/\Delta_i\), \(H_{\mathrm E}=\sum_{i:\Delta_i>0}\Delta_i/\Delta_{\min}^2\), and \(H_{\mathrm J}=\sum_{j=2}^K j/\Delta_{(j)}\). For an upper bound, the uniform factor is the largest ratio between the bound and \(H_1/\rho^2\) over all instances; for a lower bound, it is the ratio that every algorithm incurs on some instance. The last column evaluates the upper bounds at the near-pair anchor, whose positive gaps are $\varepsilon,D,\ldots,D$ with $\varepsilon\le D/K^2$. For each $\rho$-replicable algorithm, the lower bound in that column holds at the anchor or at the alternative that raises the arm with gap $\varepsilon$. \(\widetilde O\) and \(\widetilde\Omega\) suppress log factors, and the lower bounds hold for sufficiently long horizons (see the theorems for the exact conditions).}
\label{tab:comparison}
\end{table}

\paragraph{Two Matching Regimes.} The factor \(K\) is not needed on every family. On comparable gaps, REC matches \cref{thm:lower} while our algorithm is a factor \(K\) worse. On the isolated near pair with \(\varepsilon\le D/K^2\), the situation reverses: over this family and its alternatives, our algorithm attains the minimax rate \(\widetilde\Theta(1/(\rho^2\varepsilon))\), which is of order \(\rho^{-2}H_1\) at the anchor (\cref{prop:near}), while the guarantees of REC and RSE there are larger by factors of order \(KD/\varepsilon\) and \(K^2\). Whether a single algorithm can attain \(\widetilde O(\min\{H_{\mathrm E},H_{\mathrm J}\}/\rho^2)\) on every instance, and more generally which complexity replaces \(H_1\) under replicability, remains open (\cref{sec:regimes}).

A detailed discussion of related work and scope is deferred to Appendix~\ref{sec:related}.

\section{Model and Notation}\label{sec:model}
There are \(K\ge2\) arms, a horizon \(T\ge2\), and a replication parameter \(\rho\in(0,1/2]\). Pulling arm \(i\) gives a fresh observation from a distribution \(\nu_i\) supported on \([0,1]\), with mean \(\mu_i\). All observations are independent across arms and pulls. Equivalently, generate independent reward stacks \((X_{i,s})_{s\ge1}\), with \(X_{i,s}\sim\nu_i\), and reveal the next unused entry whenever arm \(i\) is selected. The algorithm's random seed \(U\), independent of these stacks, contains all of its internal randomness. Conditional on \(U\), its action is a measurable function of its observed history.

Let \(a_t\) be the arm selected in round \(t\) and \(N_i(T)=\sum_{t=1}^T\mathbf 1\{a_t=i\}\). Write \(\mu^\star=\max_i\mu_i\) and \(\Delta_i=\mu^\star-\mu_i\). The random pseudo-regret and the expected pseudo-regret of an algorithm \(A\) on an instance \(\nu=(\nu_1,\ldots,\nu_K)\) are \[\mathcal R_T=\sum_{t=1}^T\Delta_{a_t}=\sum_{i=1}^K\Delta_i N_i(T),\qquad R_{A,T}(\nu)=\mathbb E_\nu\mathcal R_T.\] We call \(R_{A,T}(\nu)\) the regret and omit \(A\) or \(\nu\) when clear. For a Bernoulli instance, we identify \(\nu\) with its mean vector \(\mu\) and write \(R_{A,T}(\mu)\). Gap-dependent upper bounds assume a unique optimal arm, relabeled as arm~1.

\begin{definition}[Replicable bandit algorithm]\label{def:rep}
An algorithm is \emph{\(\rho\)-replicable} if, for every instance \(\nu=(\nu_1,\ldots,\nu_K)\), \[\mathbb P\Bigl(\bigl(a_1^{(1)},\ldots,a_T^{(1)}\bigr)=\bigl(a_1^{(2)},\ldots,a_T^{(2)}\bigr)\Bigr)\ge1-\rho,\] where \(a_t^{(1)}\) and \(a_t^{(2)}\) are the arms pulled in round \(t\) by two executions of the algorithm that share the same internal seed \(U\) but observe independent rewards drawn from \(\nu\), and the probability is over \(U\) and the rewards of both executions.
\end{definition}

Our lower bounds require this property only on Bernoulli instances, so they apply to a larger class of algorithms.

When the optimal arm is unique, let \(0=\Delta_{(1)}<\Delta_{(2)}\le\cdots\le\Delta_{(K)}\) be the gaps in increasing order and \(\Delta_{\min}=\Delta_{(2)}\), and define
\begin{equation}\label{eq:complexities}
H_1=\sum_{i=2}^K\frac1{\Delta_i},\qquad H_{\mathrm E}=\frac{\sum_{i=2}^K\Delta_i}{\Delta_{\min}^2},\qquad H_{\mathrm J}=\sum_{j=2}^K\frac{j}{\Delta_{(j)}},
\end{equation}
written \(H_1(\mu)\), \(H_{\mathrm E}(\mu)\), and \(H_{\mathrm J}(\mu)\) when the instance must be specified. Then \(H_{\mathrm E}\ge H_1\) and \(2H_1\le H_{\mathrm J}\le KH_1\). The notations \(\widetilde O\) and \(\widetilde\Omega\) suppress logarithmic factors in the displayed parameters, including \(T\), \(K\), \(1/\rho\), and the inverse gaps.

\section{Lower Bounds}\label{sec:lower}
This section gives two lower bounds of different kinds. The first holds on a fixed family with comparable gaps: every \(\rho\)-replicable algorithm pays regret of order \((K-1)/(\rho^2\Delta)\asymp\rho^{-2}H_1\) on some member of the family, because the replication costs of different arms add. REC attains this rate on the family, so the bound is tight there. The second shows that no algorithm can pay regret of order only \(\rho^{-2}H_1\) on every instance: each algorithm has an instance, depending on the algorithm, on which an additional factor of order \(K/\log K\) is unavoidable. Both rest on the same one-sided certificate (\cref{lem:anchor-main}). All instances in this section are Bernoulli and indexed by their mean vectors \(\mu\), and \(\lambda\) denotes a real perturbation of a mean.

\subsection{First Lower Bound: The Replication Costs of Different Arms Add}\label{sec:lower-anchored}
The two-arm argument of \citet{komiyama2026replicability} compares a pair of instances. With \(K\) arms, the same comparison can be made separately for each suboptimal arm, but each comparison only shows that one of its two instances is hard, and different arms may point to different instances. We therefore use a family with one common anchor instance and, for each arm, a certificate that always charges its cost to the anchor, so that the costs of all arms are paid on the same instance.

Fix \(\Delta\in(0,1/8]\). The anchor instance and positive alternatives are \begin{align*}\mu^-&=(1/2,1/2-\Delta,\ldots,1/2-\Delta),\\ \mu^{i,+}_i&=1/2+\Delta,\qquad\mu^{i,+}_j=\mu^-_j\quad(j\ne i),\qquad i\ge2.\end{align*} Let \(\mathcal F_\Delta=\{\mu^-\}\cup\{\mu^{i,+}:i\ge2\}\). Every nonzero gap on this family belongs to \([\Delta,2\Delta]\). For the proof we interpolate along \(\mu^{i,\lambda}\), obtained by replacing coordinate \(i\) of \(\mu^-\) by \(1/2+\lambda\), with \(\lambda\in[-\Delta,\Delta]\); thus \(\mu^{i,-\Delta}=\mu^-\) and \(\mu^{i,\Delta}=\mu^{i,+}\).

\begin{theorem}[Anchored \(K\)-arm lower bound]
\label{thm:lower}
There is a universal constant \(c>0\) such that the following holds. Let \(K\ge2\), \(T\ge1\), \(0<\rho<1/18\), and \(0<\Delta\le1/8\). For every algorithm that is \(\rho\)-replicable on all Bernoulli instances, there exists \(\mu\in\mathcal F_\Delta\) such that
\begin{equation}\label{eq:lower}R_{A,T}(\mu)\ge c\min\left\{\frac{K-1}{\rho^2\Delta},\ T\Delta\right\}.\end{equation}
\end{theorem}
Every \(\mu\in\mathcal F_\Delta\) satisfies \(K/(2\Delta)\le H_1(\mu)\le(K-1)/\Delta\), so \eqref{eq:lower} is equivalent, up to a factor~\(2\) in the constant, to \(R_{A,T}(\mu)\ge c\min\{H_1(\mu)/\rho^2,\,T\Delta\}\); in particular, regret of order \(\rho^{-2}H_1\) is necessary.

\paragraph{Proof idea.} Fix a seed and an arm \(i\ge2\), and move its mean along \(\mu^{i,\lambda}\) from the anchor (\(\lambda=-\Delta\)) to the alternative (\(\lambda=\Delta\)). A low-regret algorithm rarely pulls arm \(i\) at the anchor and pulls it in most rounds at the alternative, so for some threshold \(n\) the event \(\{N_i(T)\ge n\}\) goes from unlikely to likely along the segment. Where its probability is near \(1/2\), two executions with the same seed disagree with constant probability, and replicability allows this on only a \(\rho\)-fraction of the segment. The transition must therefore happen within a window of width \(O(\rho\Delta)\). But \(\{N_i(T)\ge n\}\) depends on arm \(i\) only through its first \(n-1\) rewards, so its probability changes by at most \(2\sqrt{n-1}\) per unit change of the mean (\cref{lem:prefix,lem:local}). A window of width \(O(\rho\Delta)\) thus requires \(n=\Omega(1/(\rho\Delta)^2)\).

This shows that arm \(i\) is pulled often on some instance of the segment, but not that it is pulled often at the anchor. The one-sided certificate below closes this gap: the anchor itself pulls arm \(i\) about \(n\) times. Since this holds for every \(i\ge2\) under the same instance \(\mu^-\), the costs add: for a universal constant \(c_0>0\),
\[R_{A,T}(\mu^-)=\Delta\sum_{i=2}^K\mathbb E_{\mu^-}N_i(T)\ge c_0\,\frac{K-1}{\rho^2\Delta}.\]
Using a fixed prefix of the rewards of arm \(i\), rather than a likelihood ratio over a random number of pulls, avoids the union bound over prefixes that costs the factor \(\log(1/(\rho\Delta))\) in the two-arm proof. Complete proofs are in \cref{app:lower}.

\paragraph{The one-sided certificate.} Call a seed \(u\) \emph{good} for arm \(i\) if its conditional expected regret is at most \(T\Delta/8\) at both \(\mu^-\) and \(\mu^{i,+}\). Unless one endpoint already has regret at least \(T\Delta/32\), which gives the second term in \eqref{eq:lower}, good seeds have probability greater than \(1/2\). For a good seed, Markov's inequality shows that \(\{N_i(T)\ge\lceil T/2\rceil\}\) has probability at most \(1/4\) at \(\mu^-\) and at least \(3/4\) at \(\mu^{i,+}\). Following \citet{komiyama2026replicability}, the threshold in the argument above is the smallest count with this property, the \emph{critical count}
\begin{equation}\label{eq:critical-main}N_i^c(u)=\min\left\{n\in\{0,\ldots,T\}:\mathbb P_{\mu^-,u}(N_i(T)\ge n)\le\frac14,\ \mathbb P_{\mu^{i,+},u}(N_i(T)\ge n)\ge\frac34\right\}.\end{equation}
In the two-arm proof, the minimality of \(N_i^c(u)\) shows only that one of the two endpoints is costly. It is in fact one-sided.

\begin{lemma}[One-sided critical-count certificate]\label{lem:anchor-main}
For every good seed, \(1\le N_i^c(u)\le\lceil T/2\rceil\), and \begin{equation}\label{eq:anchor-main}\mathbb P_{\mu^-,u}\!\left(N_i(T)\ge N_i^c(u)-1\right)>\frac14.\end{equation}
\end{lemma}
\begin{proof}
Existence follows from the preceding paragraph, and the tail at threshold zero is one. Put \(N=N_i^c(u)\). The positive-endpoint tail is nonincreasing in the threshold, so it is still at least \(3/4\) at \(N-1\). By minimality, the two conditions in \eqref{eq:critical-main} cannot both hold at \(N-1\), so the negative-endpoint condition fails, which is \eqref{eq:anchor-main}.
\end{proof}

Hence \(\mathbb E_{\mu^-,u}N_i(T)\ge(N_i^c(u)-1)/4\): a large critical count always means pulls of arm \(i\) at the anchor, which is the step \citet{komiyama2026replicability} identify as missing for a \(K\)-arm extension.

\subsection{Second Lower Bound: A Worst-Case Factor of \texorpdfstring{\(K/\log K\)}{K/log K}}\label{sec:lower-worst}
Up to the horizon cap, \cref{thm:lower} gives regret of order \(\rho^{-2}H_1\) at the anchor, and REC attains this rate when the gaps are comparable (\cref{sec:regimes}). A larger lower bound must therefore use gaps of different sizes. The next result shows that no algorithm attains \(\rho^{-2}H_1\) on every instance. Unlike in \cref{thm:lower}, the hard instance, including its gap profile, depends on the algorithm; whether a single gap profile is hard for every algorithm is open (\cref{sec:regimes}). Let \(\mathcal M_K\) denote the set of Bernoulli instances with means in \([3/8,5/8]\) and a unique optimal arm.

\begin{theorem}[Worst-case lower bound in terms of \(H_1\)]\label{thm:lower-worst}
There is a universal constant \(c>0\) such that the following holds. Let \(K\ge2\), \(0<\rho\le c\), and \(T\ge(K-1)^{5/2}/(c\rho^2)\). For every algorithm that is \(\rho\)-replicable on all Bernoulli instances, there exists \(\mu\in\mathcal M_K\) such that \begin{equation}\label{eq:lower-worst}R_{A,T}(\mu)>c\,\frac{K-1}{\rho^2\log K}\,H_1(\mu).\end{equation}
\end{theorem}

\begin{remark}
The horizon condition is necessary up to a factor of order \(\sqrt K\log K\): on \(\mathcal M_K\) the regret is at most \(T/4\) and \(H_1\ge4(K-1)\), so any bound of the form \eqref{eq:lower-worst} requires \(T\) of order at least \(K^2/(\rho^2\log K)\).
\end{remark}

\paragraph{Proof idea.} Suppose that \(R_{A,T}(\mu)\le B\rho^{-2}H_1(\mu)\) for every \(\mu\in\mathcal M_K\); we show that \(B\) must be of order at least \(K/\log K\). Fix \(\underline\Delta<\overline\Delta\) with \(\overline\Delta/\underline\Delta=2\sqrt{K-1}\), and consider the instances whose optimal arm has a fixed mean and whose gaps \(\boldsymbol\Delta=(\Delta_2,\ldots,\Delta_K)\) range over the cube \(Q=[\underline\Delta,\overline\Delta]^{K-1}\). For each arm \(i\), let \(F_i(\boldsymbol\Delta)\) be a smoothed version of \(1/\sqrt{n_i}\), where \(n_i\) is the number of pulls of arm \(i\) along the algorithm's most likely action sequence; by replicability, for most seeds this sequence has probability above \(1/2\). Three facts about \(F=\sum_iF_i\) give a contradiction.
\begin{itemize}
\item \emph{On the faces, \(F\) is small.} On the face \(\Delta_i=\underline\Delta\), arm \(i\) has the smallest gap in the cube, and the argument of \cref{sec:lower-anchored}, applied to arm \(i\), forces it to be pulled \(\Omega(1/(\rho\underline\Delta)^2)\) times. Hence \(F_i=O(\rho\underline\Delta)\) on average over the face, provided few seeds have large regret there, which the horizon condition ensures. Summed over the \(K-1\) faces, this is \(O(\rho\overline\Delta\sqrt{K-1})\).
\item \emph{Inside the cube, \(F\) is large.} The hypothesis bounds the regret averaged over \(Q\), and hence the pull counts. Since \(F_i\) decreases with the number of pulls of arm \(i\), the average of \(F\) over \(Q\) is \(\Omega\bigl(\rho\overline\Delta(K-1)/\sqrt{B\log K}\bigr)\).
\item \emph{Replicability limits how fast \(F\) changes.} Along a fixed action sequence, the reward scores of different arms are orthogonal. By the Cauchy--Schwarz inequality, the rate at which each \(F_i\) changes with its own gap \(\Delta_i\), summed over \(i\), is at most \(\sqrt{K-1}\) times the probability that two executions with the same seed disagree, which is at most \(\rho\) on average. Integrating by parts over the cube, the average of \(F\) over \(Q\) exceeds its average over the faces by \(O(\rho\overline\Delta\sqrt{K-1})\).
\end{itemize}
Together, these give \((K-1)/\sqrt{B\log K}=O(\sqrt{K-1})\), that is, \(B=\Omega(K/\log K)\). The factor \(\log K\) comes from averaging \(1/\Delta_i\) over gaps that range over a factor \(2\sqrt{K-1}\). The full proof, including the precise definition of \(F_i\), is in \cref{app:worst}.

\section{Jointly Replicable Successive Elimination}\label{sec:algorithm}
\Cref{thm:lower} shows that regret of order \(\rho^{-2}H_1\) is necessary, and \cref{thm:lower-worst} that every algorithm exceeds it by a factor of order \(K/\log K\) on some instance. The armwise guarantee of RSE \citep{komiyama2026replicability}, which bounds the regret by \(CH_1\bigl(\log T+K^2\rho^{-2}\log(K\log T/\rho)\bigr)\), carries a factor \(K^2\) in its replication term. That factor comes from replicating each arm's elimination decision separately: each of the \(K\) decisions receives a share \(\rho/K\) of the replicability budget, and the sample cost of a replicable decision grows as the inverse square of its budget. Our algorithm instead replicates the vector of all active arms' estimates once per phase, so the budget is split only among the \(O(\log T)\) phases. Its regret exceeds \(\rho^{-2}H_1\) by at most a factor of order \(K\), matching \cref{thm:lower-worst} up to logarithmic factors.

\subsection{Statistical Primitive and Algorithm}
The only non-elementary statistical primitive used in the upper bound is the following consequence of Theorem~4.9 of \citet{hopkins2024}.

\Needspace{10\baselineskip}
\begin{proposition}[Replicable vector mean estimation]
\label{thm:primitive}
There are universal constants \(C_{\mathrm{ME}}\ge1\) and \(c_{\mathrm{ME}}\in(0,1]\) with the following property. For a distribution on \(\mathbb R^d\) with covariance at most \(I_d\), accuracy \(\epsilon\in(0,1)\), replication parameter \(\eta\in(0,1/2]\), and failure probability \(0<\delta\le c_{\mathrm{ME}}\eta\), an estimator \(\operatorname{JointRepMean}\) uses \begin{equation}\label{eq:primitive-n}n(d,\epsilon,\eta,\delta)=\left\lceil C_{\mathrm{ME}}\frac{d}{\eta^2\epsilon^2}\log^3\!\left(\frac{ed}{\delta}\right)\right\rceil\end{equation} independent vector samples. Its output has \(\ell_\infty\) error at most \(\epsilon\) with probability at least \(1-\delta\). On two independent samples with a shared seed, the outputs are equal with probability at least \(1-\eta\).
\end{proposition}

Replicably estimating a single mean to accuracy \(\epsilon\) takes of order \(1/(\eta^2\epsilon^2)\) samples \citep{impagliazzo2022reproducibility}. Estimating \(d\) means separately, each with replication parameter \(\eta/d\) so that a union bound gives \(\eta\), would take of order \(d^2/(\eta^2\epsilon^2)\) samples per coordinate. \Cref{thm:primitive} needs only \(d/(\eta^2\epsilon^2)\) vector samples, up to the logarithm, a factor \(d\) fewer; this saving is the source of our improvement.\footnote{\Cref{thm:primitive} is Theorem~4.9 of \citet{hopkins2024} for a tiling with surface-area parameter \(O(d)\), with a rescaled replication parameter. The estimator uses a tiling membership oracle, and we make no polynomial-time claim without it; this affects computation, not the number of pulls.}

To apply \cref{thm:primitive} in a bandit, we form vector samples from sweeps. For an active set \(\mathcal A=\{i_1<\cdots<i_m\}\), a sweep pulls each active arm once, in increasing index order. Its rewards form a vector with product distribution \(\bigotimes_{i\in\mathcal A}\nu_i\) and covariance at most \(I_m/4\), and successive sweeps give independent vectors. One vector sample thus costs \(m\) pulls, so a phase with \(m\) active arms and accuracy of order \(r\) uses about \(m\cdot m/(\eta^2r^2)\) pulls. \Cref{sec:upper-analysis} turns this cost into the rank-weighted complexity \(H_{\mathrm J}\).

Set \begin{equation}\label{eq:parameters}P=1+\lceil\log_2T\rceil,\quad\eta=\frac\rho P,\quad\delta=\min\left\{\frac{c_{\mathrm{ME}}\eta}{2},\frac1{4TP}\right\},\quad r_p=2^{-p},\quad\gamma_p=\frac{r_p}{8}.\end{equation} Here \(P\) is the maximum number of phases, \(r_p\) is the elimination radius of phase \(p\), and \(\eta=\rho/P\) is the replication budget of each phase. The master seed contains independent seeds \(U_0,\ldots,U_{P-1}\). Each phase uses fresh observations and its own seed. \Cref{alg:joint} specifies the complete action sequence, including what happens when a phase does not fit in the remaining horizon.

\begin{algorithm}[htbp]
\caption{\textsc{JointRep-SE}: jointly replicable successive elimination}
\label{alg:joint}
\small
\begin{algorithmic}[1]
\REQUIRE \(K\), \(T\), \(\rho\); parameters in \eqref{eq:parameters}; independent seeds \(U_0,\ldots,U_{P-1}\); the estimator \(\operatorname{JointRepMean}\) of \cref{thm:primitive}.
\STATE \(\mathcal A\gets[K]\), \(t\gets0\), \(p\gets0\).
\WHILE{\(p<P\) and \(|\mathcal A|>1\)}
  \STATE \(m\gets|\mathcal A|\), \(n_p\gets n(m,\gamma_p,\eta,\delta)\).
  \IF{\(t+mn_p>T\)}
    \STATE Sweep through \(\mathcal A\) in increasing index order until time \(T\) without calling the estimator, and stop.
  \ENDIF
  \STATE Sweep through \(\mathcal A\) in increasing index order \(n_p\) times, and let \(Y_{p,s}\in[0,1]^m\) collect the rewards of sweep \(s\).
  \STATE \(\widetilde\mu_p\gets\operatorname{JointRepMean}(m,\gamma_p,\eta,\delta)(Y_{p,1},\ldots,Y_{p,n_p};U_p)\).
  \STATE \(\mathcal A\gets\{i\in\mathcal A:\widetilde\mu_{p,i}\ge\max_{j\in\mathcal A}\widetilde\mu_{p,j}-r_p\}\).
  \STATE \(t\gets t+mn_p\), \(p\gets p+1\).
\ENDWHILE
\STATE Pull the smallest-index arm of \(\mathcal A\) until time \(T\).
\end{algorithmic}
\end{algorithm}

\subsection{Guarantees and the Main Analytical Steps}\label{sec:upper-analysis}
The guarantee has two parts: the algorithm reproduces its entire action sequence with probability at least \(1-\rho\), and its regret weights the arm with the \(j\)-th smallest gap by its rank \(j\) rather than by a power of \(K\). After stating it, we explain the two steps behind it: how the estimator calls of two executions are coupled across adaptively chosen phases, and how the shrinking number of active arms turns into the rank-weighted complexity.

\begin{theorem}[Exact replication and rank-sensitive regret]\label{thm:upper}
There is a universal constant \(C\) such that \cref{alg:joint} is \(\rho\)-replicable on all instances with rewards in \([0,1]\), and for every such instance with a unique optimal arm, \[R_T\le C\,\frac{\log^2T\,\log^3(KT/\rho)}{\rho^2}\sum_{j=2}^K\frac{j}{\Delta_{(j)}}+2\le C\,\frac{K\log^2T\,\log^3(KT/\rho)}{\rho^2}\,H_1+2.\]
\end{theorem}

The factor \(\log^2T\) comes from splitting the replication budget among at most \(P\) phases, and \(\log^3(KT/\rho)\) from the logarithm in \eqref{eq:primitive-n}. We write \(H=P^2L^3/\rho^2\) with \(L=\log(C_0KTP/\rho)\) for a suitable universal constant \(C_0\ge e\); then \(L\) bounds the logarithm in \eqref{eq:primitive-n} in every phase, and \(H\le C\log^2T\,\log^3(KT/\rho)/\rho^2\) (\cref{app:upper}).

\textbf{Coupling Adaptive Executions.}
Condition on the two histories at a phase boundary and on agreement of all earlier estimator outputs. Both executions then have the same active set, phase length, and remaining horizon. The new reward-stack entries are independent between runs and independent of the conditioned past. The phase seed is still fresh. Hence \cref{thm:primitive} bounds the conditional probability of different vector outputs by \(\eta\). Equal outputs give equal subsequent decisions. A truncated phase follows a common deterministic schedule and introduces no additional disagreement. A union bound over phases costs \(P\eta=\rho\), with no union bound over arms.

\textbf{From Changing Dimension to Regret.}
With probability at least \(1-1/(4T)\), all estimator calls are accurate. On this event, the best arm survives and every arm with \(\Delta_i>5r_p/4\) is removed after phase \(p\). So if \(m_p\) arms are active at the start of phase \(p\), each has gap at most \(5r_p/2\). The phase uses at most \(CHm_p/r_p^2\) vector samples, each costing \(m_p\) pulls with gap at most \(5r_p/2\), so its regret is at most \(CHm_p^2/r_p\), also when truncated.

To turn this into \(H_{\mathrm J}\), let \(M(x)=|\{i:\Delta_i\le x\}|\), including the optimal arm. Then
\begin{equation}\label{eq:rank-identity-main}M(x)^2-1=\sum_{j=2}^K(2j-1)\mathbf 1\{\Delta_{(j)}\le x\}.\end{equation}
This identity splits the cost \(m_p^2\) of a phase among its active arms, charging \(2j-1\) to the arm with the \(j\)-th smallest gap. That arm is active only while \(r_p\) is at least of order \(\Delta_{(j)}\), and the sum of \(1/r_p\) over these phases is dominated by the last one, so the arm is charged of order \(j/\Delta_{(j)}\) in total. Formally, using \(m_p\le M(5r_p/2)\) and \(m_p^2\le4(m_p^2-1)/3\) for sampled phases, \[\sum_{p\text{ sampled}}\frac{m_p^2}{r_p}\le C\sum_{j=2}^K(2j-1)\sum_{p:\Delta_{(j)}\le5r_p/2}\frac1{r_p}\le C'\sum_{j=2}^K\frac{j}{\Delta_{(j)}}.\]
The full proof, including final exploitation and the expectation on failure events, is in \cref{app:upper}.

\section{Tightness of the Bounds}\label{sec:regimes}
We compare our bounds with existing guarantees. The comparisons concern polynomial dependence on the parameters; exact logarithms and parameter conditions are those of the theorems. We use the guarantees of \citet{komiyama2026replicability}: REC has regret at most \(CH_{\mathrm E}\bigl(\log T+\rho^{-2}\log(K\log T/\rho)\bigr)\), and RSE satisfies both this bound and \(CH_1\bigl(\log T+K^2\rho^{-2}\log(K\log T/\rho)\bigr)\).

\subsection{Comparable Gaps}
If \(\Delta\le\Delta_i\le C_\Delta\Delta\) for all \(i\ge2\) and a constant \(C_\Delta\), then \(H_1\asymp\frac K\Delta,\,\, H_{\mathrm E}\asymp\frac K\Delta,\,\, H_{\mathrm J}\asymp\frac{K^2}\Delta.\) REC therefore attains regret of order \(\rho^{-2}H_1\) at every such instance, whereas the guarantee of our algorithm is a factor \(K\) larger. On \(\mathcal F_\Delta\), \cref{thm:lower} and REC give matching rates \begin{equation}\label{eq:comparable-match}\inf_{A:\rho\text{-replicable}}\ \sup_{\mu\in\mathcal F_\Delta}R_{A,T}(\mu)=\widetilde\Theta\!\left(\min\left\{T\Delta,\frac K{\rho^2\Delta}\right\}\right)\end{equation} under the conditions of \cref{thm:lower}, where the infimum is over algorithms that are \(\rho\)-replicable on all Bernoulli instances. The upper bound uses the deterministic cap \(\mathcal R_T\le2T\Delta\) on this family.

\subsection{An Isolated Near-Optimal Pair}
Let \(K\ge3\) and \(0<\varepsilon\le D\le1/8\). The anchor \(\mu^-\) of the isolated near pair has \(\mu^-_1=1/2\), \(\mu^-_2=1/2-\varepsilon\), and \(\mu^-_j=1/2-D\) for \(j\ge3\). For each \(i\ge2\), the alternative \(\mu^{i,+}\) replaces the mean of arm \(i\) by \(1/2+\Delta_i\), where \(\Delta_i\) is its gap at the anchor. Let \(\mathcal F_{\varepsilon,D}\) consist of the anchor and these \(K-1\) alternatives. At the anchor, \begin{align}H_1=\frac1\varepsilon+\frac{K-2}{D},\quad H_{\mathrm J}=\frac2\varepsilon+\frac{K(K+1)/2-3}{D},\quad H_{\mathrm E}=\frac{\varepsilon+(K-2)D}{\varepsilon^2}.\label{eq:twolevel}\end{align} When \(\varepsilon\le D/K^2\), the first two are \(\Theta(1/\varepsilon)\), while \(H_{\mathrm E}=\Theta(KD/\varepsilon^2)\). Only arms~1 and~2 remain active at precisions below \(D\), so in \(H_{\mathrm J}\) the term \(1/\varepsilon\) carries the rank weight \(2\) rather than a power of \(K\).

\begin{proposition}[Matching rate on the near-pair family]\label{prop:near}
Suppose \(K\ge3\), \(0<\varepsilon\le D/K^2\), \(D\le1/8\), \(0<\rho<1/18\), and \(T\ge1/(\rho^2\varepsilon^2)\). Then \[\frac{c}{\rho^2\varepsilon}\le\inf_{A:\rho\text{-replicable}}\sup_{\mu\in\mathcal F_{\varepsilon,D}}R_{A,T}(\mu)\le\frac{C\log^2T\,\log^3(KT/\rho)}{\rho^2\varepsilon}+2.\]
\end{proposition}

The lower bound follows by running the proof of \cref{thm:lower} on arm~2 alone, between \(\mu^-\) and \(\mu^{2,+}\), with \(\Delta=\varepsilon\); the horizon condition makes the term \(T\varepsilon\) inactive. For the upper bound, raising arm~2 leaves a gap \(\varepsilon\) and moves the other gaps to \(D+\varepsilon\), and raising an arm with gap \(D\) makes all remaining gaps at least \(D\), so \(H_{\mathrm J}=O(1/\varepsilon)\) on the whole family. \Cref{app:regimes} gives the details.

\Cref{prop:near} bounds the worst case over the family, not each instance. At the anchor and at \(\mu^{2,+}\), \(H_1=\Theta(1/\varepsilon)\), so the guarantee of \textsc{JointRep-SE} is of order \(\rho^{-2}H_1\) there. When an arm \(i\ge3\) is raised, the other gaps are \(D,D+\varepsilon,2D,\ldots,2D\), so \(H_1(\mu^{i,+})=\Theta(K/D)\) and \(H_{\mathrm J}(\mu^{i,+})=\Theta(K^2/D)\); the guarantee then exceeds \(\rho^{-2}H_1\) by a factor of order \(K\), but it stays within the familywise rate because \(K^2/D\le1/\varepsilon\). At the anchor, the guarantees of REC and RSE are of order \(KD/(\rho^2\varepsilon^2)\) and \(K^2/(\rho^2\varepsilon)\) up to logarithms, larger than the familywise rate by factors of order \(KD/\varepsilon\) and \(K^2\).

\subsection{General Gap Profiles}
By \cref{thm:lower-worst,thm:upper}, the best factor multiplying \(\rho^{-2}H_1\) in a uniform guarantee is of order \(K\) up to logarithmic factors, and the two families above show that this factor is not needed on every family. \Cref{thm:lower-worst} does not identify a hard gap profile: its instance depends on the algorithm, because the proof uses replicability on a whole cube of gap profiles spread over a factor \(2\sqrt{K-1}\). It is open whether there is a single multiset of gaps \(g\) such that every \(\rho\)-replicable algorithm incurs regret of order \(K\rho^{-2}H_1(g)\), up to logarithmic factors, on some instance obtained by assigning the gaps of \(g\) to the arms. More generally, the instance-dependent complexity that replaces \(H_1\) under replicability is unknown; in particular, we do not know whether a single algorithm can attain regret \(\widetilde O(\min\{H_{\mathrm E},H_{\mathrm J}\}/\rho^2)\) on every instance, matching REC on comparable gaps and \textsc{JointRep-SE} on the isolated near pair.

\section{Discussion}\label{sec:discussion}
We studied how the regret of \(\rho\)-replicable algorithms depends on the number of arms. In the worst case over instances, replicability costs a factor of order \(K\) beyond \(\rho^{-2}H_1\), up to logarithmic factors. Every \(\rho\)-replicable algorithm pays a factor of order \(K/\log K\) on some instance, and \textsc{JointRep-SE} pays at most a factor of order \(K\) on every instance; previous guarantees lose a factor of at least \(K^2\). The lower bounds combine common anchoring, which lets the replication costs of different arms add, with an integration over a cube of gap vectors that uses the orthogonality of the reward scores of different arms along a fixed action sequence. The upper bound replicates the vector of estimates once per phase, so the replicability budget is not divided among the arms.

The instance-dependent complexity that replaces \(H_1\) under replicability remains to be identified. On both families of \cref{sec:regimes}, comparable gaps and the isolated near pair, the familywise minimax rate is of order \(\rho^{-2}H_1\) at the anchor. It would be interesting to know whether some multiset of gaps forces the factor \(K\) for every algorithm when its gaps are assigned to the arms in an unknown order, and whether a single algorithm can attain regret \(\widetilde O(\min\{H_{\mathrm E},H_{\mathrm J}\}/\rho^2)\) on every instance, matching REC on comparable gaps and joint elimination on the isolated near pair. Sharper composition across phases could also reduce the logarithmic factors, and a computationally efficient joint estimator would remove the need for the tiling membership oracle.


\section*{AI Disclosure}
Generative AI was used to assist with polishing the mathematical exposition and proof details, searching and parsing existing literature and with preparing and checking the \LaTeX{} project.

\bibliography{references}

\clearpage
\appendix
\crefalias{section}{appendix}
\section{Related Work and Scope}\label{sec:related}

\textbf{Replicability in Learning.} \citet{impagliazzo2022reproducibility} introduced \(\rho\)-replicability with shared internal randomness, gave replicable algorithms for statistical queries, heavy hitters, medians, and halfspace learning, and proved nearly tight bounds showing that replicable statistical queries cost a factor of order \(\rho^{-2}\) in samples. \citet{ghazi2021userlevel} introduced a closely related generalization of global stability that allows public randomness, in the context of user-level private learning. Subsequent work connected replicability to other stability notions: \citet{bun2023stability} established equivalences and separations with differential privacy and adaptive generalization, \citet{kalavasis2023statistical} showed information-theoretic equivalences with total-variation indistinguishability, and \citet{chase2023replicability} and \citet{dixon2023list} studied list replicability and global stability, in which the number of distinct outputs is bounded. \citet{hopkins2024} determined the cost of replicable estimation in high dimension; in particular, replicable \(\ell_\infty\) estimation of the biases of \(N\) coins to accuracy \(\epsilon\) requires \(\widetilde\Theta(N/(\rho^2\epsilon^2))\) samples of all coins, a factor of order \(N\) beyond the cost of a single coin.

\textbf{Replicability in Bandits and Reinforcement Learning.} \citet{esfandiari2023replicable} introduced replicable bandit algorithms, requiring agreement of the entire action sequence, which is also our requirement; replication of only a final recommended arm would not suffice for our count-based lower bounds. Their phased elimination for \(K\)-armed bandits has regret \(\widetilde O(K^2H_1/\rho^2)\), and they also treat linear bandits. \citet{komiyama2026replicability} proposed REC and RSE, showed that the cost of replication becomes asymptotically negligible as \(T\to\infty\) for a fixed instance, and proved the two-arm lower bound discussed in the introduction. \citet{deb2026} study replicable UCB-based exploration; their multi-armed guarantee also carries a factor \(K^2\). \citet{chen2025regret} study list replicability for bandits, where executions with independent randomness may produce at most a bounded number of distinct action sequences, and show that a list of size at least \(K\) is necessary for sublinear regret. With shared randomness, a single action sequence must be reproduced, and the question is instead how much regret this costs. In reinforcement learning, \citet{eaton2023replicable} give replicable algorithms for episodic tasks, and \citet{karbasi2023replicability} for discounted tabular problems with a generative model.

\textbf{Lower Bounds for Bandits.} Without replicability, instance-dependent lower bounds go back to \citet{lai1985}, and finite-time versions rest on the change-of-measure arguments of \citet{kaufmann2016complexity} and \citet{garivier2019explore}; see \citet{lattimore2020bandit}. These arguments compare an anchor instance with alternatives that raise one arm, and the divergence between them is expressed through expected pull counts under the anchor, so the costs of different arms add automatically. The two-arm replicable argument of \citet{komiyama2026replicability} lacks this structure: it shows that one of two instances is costly, without determining which. Our one-sided certificate restores the anchoring and makes the costs add. \Cref{thm:lower-worst} has no analogue without replicability, since UCB is within a factor of order \(\log T\) of \(H_1\) on every instance. Like lower bounds for replicable estimation \citep{impagliazzo2022reproducibility,hopkins2024}, it exploits replicability across a continuum of instances, here a cube of gap vectors, but it must also handle adaptively collected data and regret that weighs each arm by its gap.

\textbf{Elimination and Batched Bandits.} Successive elimination \citep{evendar2006action} and its phased variant with geometrically decreasing radii \citep{auer2010ucb} underlie our algorithm, as well as the replicable algorithms of \citet{esfandiari2023replicable} and \citet{komiyama2026replicability}. Replicable algorithms are naturally batched, since a decision can be replicated only after enough data has been collected; batched bandits \citep{perchet2016batched,gao2019batched} study how regret depends on the number of policy updates. Our algorithm uses \(O(\log T)\) phases and divides the replicability budget among them, which gives the factor \(\log^2T\) in \cref{thm:upper}.

\textbf{Differential Privacy in Bandits.} Replicability is closely related to differential privacy \citep{bun2023stability,kalavasis2023statistical}, but the two costs behave differently in bandits. Under differential privacy with parameter \(\epsilon\), the optimal regret is of order \(\sum_{i:\Delta_i>0}\log T/\Delta_i+K\log T/\epsilon\) \citep{shariff2018differentially,sajed2019optimal}, with refined problem-dependent bounds by \citet{azize2022privacy}, so the price of privacy is an additive term that does not depend on the gaps. Under replicability, the cost multiplies the inverse gaps: regret of order \(\rho^{-2}H_1\) is necessary when the gaps are comparable, and \cref{thm:lower-worst} shows an additional factor of order \(K/\log K\) in the worst case.

\textbf{High-dimensional Estimation Versus Sequential Allocation.} \citet{hopkins2024} provide the high-dimensional mean-estimation result used here, and we do not claim a new estimator or tiling construction. Their joint estimation guarantee supplies a linear dependence on the active dimension in vector samples. The bandit analysis must additionally pay for each coordinate observation, couple adaptively selected distributions, and account for regret at different gap scales. Conversely, lower bounds for replicably estimating every coordinate in a multi-coin problem do not directly yield regret lower bounds, since a bandit algorithm can concentrate on a good arm without learning every coordinate to equal precision; \cref{thm:lower-worst} is a regret analogue that accounts for this.

\textbf{Comparison with Asymptotically Free Replication.} The RSE bound separates its \(H_1\log T\) term from the replication term, which grows only logarithmically in \(\log T\) for fixed \(K\), \(\rho\), and gaps. Our upper bound has \(P^2L^3=O(\log^5T)\) under those fixed parameters. Accordingly, its advantage concerns the polynomial dependence on the number of arms and on the gap profile, not a better asymptotic dependence on \(T\) for a fixed instance.

\section{Proof of the Anchored Lower Bound}\label{app:lower}
We prove \cref{thm:lower}. Throughout, \(\mu^-\), \(\mu^{i,+}\) and \(\mu^{i,\lambda}\) are the instances of \cref{sec:lower-anchored}, so every mean lies in \([3/8,5/8]\), and \(\mu^{i,-\Delta}=\mu^-\), \(\mu^{i,\Delta}=\mu^{i,+}\). A subscript \(u\) on a probability or expectation means that the seed is fixed to \(u\); the law of the seed does not depend on the instance. For a fixed seed, the algorithm is a deterministic function of the finitely many reward bits it can observe, so every event probability is a polynomial in \(\lambda\) whose coefficients are measurable in \(u\). In particular, all quantities defined below are measurable.

\subsection{Two Facts for a Fixed Seed}

\begin{lemma}[Prefix determination]\label{lem:prefix}
Fix a seed \(u\), an arm \(i\), and \(n\in\{1,\ldots,T\}\). The event \(\{N_i(T)\ge n\}\) is determined by the first \(n-1\) rewards of arm \(i\) and the rewards of the other arms.
\end{lemma}
\begin{proof}
Run the algorithm with seed \(u\) on two reward stacks that agree on the first \(n-1\) rewards of arm \(i\) and on all rewards of the other arms. Until arm \(i\) is pulled for the \(n\)-th time, the two runs observe the same rewards and therefore take the same actions. Hence either both runs make an \(n\)-th pull of arm \(i\) by round \(T\), and in the same round, or neither does.
\end{proof}

\begin{lemma}[Local sensitivity]\label{lem:local}
Fix a seed \(u\), an arm \(i\ge2\), and \(n\in\{1,\ldots,T\}\). For all \(\lambda,\lambda'\in[-\Delta,\Delta]\), \[\bigl|\mathbb P_{\mu^{i,\lambda},u}(N_i(T)\ge n)-\mathbb P_{\mu^{i,\lambda'},u}(N_i(T)\ge n)\bigr|\le2\sqrt{n-1}\,|\lambda-\lambda'|.\]
\end{lemma}
\begin{proof}
The rewards of the other arms have the same law under \(\mu^{i,\lambda}\) and \(\mu^{i,\lambda'}\) and are independent of the rewards of arm \(i\). By \cref{lem:prefix}, the difference is therefore at most the total variation distance between \(\mathrm{Ber}(p)^{\otimes(n-1)}\) and \(\mathrm{Ber}(p')^{\otimes(n-1)}\), where \(p=1/2+\lambda\) and \(p'=1/2+\lambda'\). By Pinsker's inequality and \(\operatorname{kl}(p,p')\le(p-p')^2/(p'(1-p'))\le\frac{64}{15}(p-p')^2\) for \(p'\in[3/8,5/8]\), this distance is at most \(\sqrt{32(n-1)/15}\,|p-p'|\le2\sqrt{n-1}\,|\lambda-\lambda'|\).
\end{proof}

\subsection{Good Seeds and the Critical Count}\label{app:good-seeds}
For each \(i\ge2\), let \[G_i^-=\{u:\mathbb E_{\mu^-,u}\mathcal R_T\le T\Delta/8\},\qquad G_i^+=\{u:\mathbb E_{\mu^{i,+},u}\mathcal R_T\le T\Delta/8\},\qquad G_i=G_i^-\cap G_i^+.\] If \(\mathbb P(G_i^-)\le3/4\) for some \(i\), then \(R_{A,T}(\mu^-)\ge\mathbb E\bigl[\mathbf 1\{U\notin G_i^-\}\,\mathbb E_{\mu^-,U}\mathcal R_T\bigr]\ge T\Delta/32\), and the same holds at \(\mu^{i,+}\) if \(\mathbb P(G_i^+)\le3/4\). In either case \eqref{eq:lower} holds. We therefore assume from now on that \(\mathbb P(G_i^-)>3/4\) and \(\mathbb P(G_i^+)>3/4\) for every \(i\), so that \(\mathbb P(G_i)>1/2\).

Fix \(i\) and \(u\in G_i\). Since \(\mathcal R_T\ge\Delta N_i(T)\) at \(\mu^-\) and \(\mathcal R_T\ge\Delta(T-N_i(T))\) at \(\mu^{i,+}\), Markov's inequality with \(n_*=\lceil T/2\rceil\) gives \[\mathbb P_{\mu^-,u}(N_i(T)\ge n_*)\le\frac14,\qquad\mathbb P_{\mu^{i,+},u}(N_i(T)\ge n_*)\ge\frac34.\] Hence the critical count \(N_i^c(u)\) of \eqref{eq:critical-main} exists and is at most \(n_*\). Applying \cref{lem:local} with \(n=N_i^c(u)\) at the two endpoints gives \(1/2\le4\Delta\sqrt{N_i^c(u)-1}\), so \(N_i^c(u)-1\ge1/(64\Delta^2)\ge1\). Together with \cref{lem:anchor-main}, this yields \begin{equation}\label{eq:one-sided-appendix}\mathbb E_{\mu^-,u}N_i(T)\ge\frac{N_i^c(u)-1}{4}\ge\frac{N_i^c(u)}{8}\qquad(u\in G_i).\end{equation}

\subsection{Replication Forces Large Critical Counts}
This subsection makes the window argument of \cref{sec:lower-anchored} precise. Fix \(i\) and \(u\in G_i\), and write \(N=N_i^c(u)\) and \(q(\lambda)=\mathbb P_{\mu^{i,\lambda},u}(N_i(T)\ge N)\). By \cref{lem:local}, \(q\) is continuous; since \(q(-\Delta)\le1/4\) and \(q(\Delta)\ge3/4\), there is \(z\in(-\Delta,\Delta)\) with \(q(z)=1/2\). Let \(\ell(u)=\min\{1/(12\sqrt N),\Delta\}\). One of the intervals \([z,z+\ell(u)]\) and \([z-\ell(u),z]\) lies in \([-\Delta,\Delta]\), and on it \(|q(\lambda)-1/2|\le2\sqrt N\,\ell(u)\le1/6\) by \cref{lem:local}.

Let \(D_i(u,\lambda)\) be the probability that two executions with seed \(u\) and independent rewards on \(\mu^{i,\lambda}\) produce different action sequences. Given the seed, the indicators of \(\{N_i(T)\ge N\}\) in the two executions are independent with mean \(q(\lambda)\), and the action sequences differ whenever these indicators differ. Hence \(D_i(u,\lambda)\ge2q(\lambda)(1-q(\lambda))\ge4/9\) on the interval above, and \[\int_{-\Delta}^{\Delta}D_i(u,\lambda)\,d\lambda\ge\frac49\,\ell(u)\qquad(u\in G_i).\] Replication at every \(\mu^{i,\lambda}\) gives \(\mathbb E\,D_i(U,\lambda)\le\rho\). Integrating over \(\lambda\) and exchanging the order of integration, \begin{equation}\label{eq:integrated-rep}\mathbb E\bigl[\mathbf 1\{U\in G_i\}\,\ell(U)\bigr]\le\frac92\,\rho\Delta.\end{equation} The interval depends on the seed, so no single interpolating instance needs to be hard for every seed.

Let \(V_i=G_i\cap\{\ell<\Delta\}\). If \(\mathbb P(G_i\setminus V_i)\ge1/4\), then \eqref{eq:integrated-rep} gives \(\Delta/4\le9\rho\Delta/2\), that is, \(\rho\ge1/18\), a contradiction. Since \(\mathbb P(G_i)>1/2\), we get \(\mathbb P(V_i)>1/4\). On \(V_i\), \(\ell(U)=1/(12\sqrt{N_i^c(U)})\), so \eqref{eq:integrated-rep} gives \(\mathbb E\bigl[\mathbf 1\{U\in V_i\}\,N_i^c(U)^{-1/2}\bigr]\le54\rho\Delta\). Let \(\bar n_i=\mathbb E[N_i^c(U)\mid U\in V_i]\). Since \(x\mapsto x^{-1/2}\) is convex, Jensen's inequality gives \(\mathbb P(V_i)\,\bar n_i^{-1/2}\le54\rho\Delta\), and therefore \begin{equation}\label{eq:critical-explicit}\bar n_i\ge\frac{1}{(216\,\rho\Delta)^2}.\end{equation}

\subsection{Summation at the Anchor}
Integrating \eqref{eq:one-sided-appendix} over \(V_i\) and using \(\mathbb P(V_i)>1/4\) and \eqref{eq:critical-explicit}, \[\mathbb E_{\mu^-}N_i(T)\ge\frac18\,\mathbb E\bigl[\mathbf 1\{U\in V_i\}\,N_i^c(U)\bigr]=\frac{\mathbb P(V_i)\,\bar n_i}{8}\ge\frac{c_0}{\rho^2\Delta^2}\] for a universal constant \(c_0>0\). Each of these \(K-1\) inequalities is an expectation under the same instance \(\mu^-\), although the seed sets \(V_i\) differ across arms. Summing them, \[R_{A,T}(\mu^-)=\Delta\sum_{i=2}^K\mathbb E_{\mu^-}N_i(T)\ge c_0\,\frac{K-1}{\rho^2\Delta}.\] Combined with the endpoint case of \cref{app:good-seeds}, some \(\mu\in\mathcal F_\Delta\) satisfies \[R_{A,T}(\mu)\ge\min\Bigl\{\frac{T\Delta}{32},\,c_0\,\frac{K-1}{\rho^2\Delta}\Bigr\},\] which proves \eqref{eq:lower}.
\section{Proof of the Worst-Case Lower Bound}
\label{app:worst}
We prove \cref{thm:lower-worst}. We use the conventions of \cref{app:lower}: a subscript \(u\) fixes the seed, whose law does not depend on the instance, and for a fixed seed every event probability is a polynomial in the means with coefficients measurable in \(u\). For an instance \(\mu\) and a seed \(u\), let \(D_u(\mu)\) be the probability that two executions with seed \(u\) and independent rewards produce different action sequences, so that \(\mathbb E\,D_U(\mu)\le\rho\). Throughout, \(m=K-1\) and \(R(\mu)=R_{A,T}(\mu)\). Let \(c\in(0,1/4]\) be a universal constant, fixed at the end of the proof, and assume \(\rho\le c\) and \(T\ge m^{5/2}/(c\rho^2)\). Fix an algorithm that is \(\rho\)-replicable on all Bernoulli instances, let \[B=\frac{c\,m}{\log(m+1)},\] and suppose, for contradiction, that \begin{equation}\label{eq:worst-hyp}R(\mu)\le\frac{B}{\rho^2}\,H_1(\mu)\qquad\text{for every }\mu\in\mathcal M_K.\end{equation}
\Cref{app:worst-prelim} collects a score bound used throughout, and \cref{app:worst-endpoint} proves the endpoint lemma, the quantitative form of the window argument of \cref{sec:lower-anchored}. \Cref{app:worst-cube} defines the statistic \(F_i\) and proves the three facts used in \cref{sec:lower-worst} (\cref{lem:face,lem:interior,lem:derivative}), and \cref{app:worst-final} combines them on a cube of gap vectors.

\subsection{Preliminaries}\label{app:worst-prelim}
For a fixed seed, the event \(\{a_{1:T}=\tau\}\) is determined by the first \(n_j(\tau)\) rewards of each arm \(j\), where \(n_j(\tau)\) is the number of pulls of arm \(j\) in \(\tau\); the argument is that of \cref{lem:prefix}. Two further facts are used repeatedly. First, if an event \(E\) is determined by the action sequence and \(q=\mathbb P_{\mu,u}(E)\), then the indicators of \(E\) in the two executions are independent given the seed, so \begin{equation}\label{eq:event-disagree}D_u(\mu)\ge2q(1-q).\end{equation} Second, \(D_u(\mu)=1-\sum_\tau q_\tau^2\), where \(q_\tau=\mathbb P_{\mu,u}(a_{1:T}=\tau)\); in particular \(D_u(\mu)\ge1-\max_\tau q_\tau\).

\begin{lemma}[Score bound]\label{lem:score}
Let \(E\) be determined by the first \(n_j\) rewards of arms \(j\) in a set \(S\), with means \(p_j\in[3/8,5/8]\), and by independent data whose law does not depend on \((p_j)_{j\in S}\). Then \(q(p)=\mathbb P(E)\) is a polynomial, \(\partial_jq=0\) if \(n_j=0\), and \[\sum_{j\in S:\,n_j>0}\frac{(\partial_jq)^2}{n_j}\le\frac{64}{15}\,q(1-q).\]
\end{lemma}
\begin{proof}
For \(n_j>0\), let \(Z_j=\sum_{s=1}^{n_j}(X_{j,s}-p_j)/(p_j(1-p_j))\) be the score of the first \(n_j\) rewards of arm \(j\). Differentiating the finite sum that defines \(q\) gives \(\partial_jq=\mathbb E[\mathbf 1_EZ_j]=\mathbb E[(\mathbf 1_E-q)Z_j]\). The scores are centered, orthogonal, and satisfy \(\mathbb EZ_j^2=n_j/(p_j(1-p_j))\), so Bessel's inequality gives \(\sum_jp_j(1-p_j)(\partial_jq)^2/n_j\le\mathbb E(\mathbf 1_E-q)^2=q(1-q)\). Finally, \(p_j(1-p_j)\ge15/64\).
\end{proof}

\subsection{Endpoint Exploration}\label{app:worst-endpoint}
This subsection strengthens the window argument of \cref{sec:lower-anchored}. Consider instances \(\mu^\lambda\) in which arm~1 has mean \(\theta\), arm \(i\) has mean \(\theta+\lambda\) for some \(\lambda\in[-\Delta,\Delta]\), every other arm has mean at most \(\theta-\Delta\), and all means lie in \([3/8,5/8]\). Let \(G_i\) be the set of seeds whose conditional regret is at most \(T\Delta/8\) at both \(\lambda=-\Delta\) and \(\lambda=\Delta\), and let \(N_i^c(u)\) be the critical count \eqref{eq:critical-main} for these two instances.

\begin{lemma}[Endpoint exploration]\label{lem:endpoint}
We have \(\mathbb P(U\notin G_i)\le8(R_-+R_+)/(T\Delta)\), where \(R_-\) and \(R_+\) are the expected regrets at \(\lambda=-\Delta\) and \(\lambda=\Delta\). Moreover, for a universal constant \(C_1\), \[\mathbb E\Bigl[\mathbf 1\{U\in G_i\}\bigl(N_i^c(U)-1\bigr)^{-1/2}\Bigr]\le C_1\,\rho\Delta.\]
\end{lemma}

Unlike the window argument of \cref{sec:lower-anchored}, the proof integrates the disagreement probability over the whole interval \([-\Delta,\Delta]\), rather than over a window around the point where the count event has probability \(1/2\).

\begin{proof}
Write \(\mu^\mp=\mu^{\mp\Delta}\). The bound on \(\mathbb P(U\notin G_i)\) follows from Markov's inequality and a union bound. Fix \(u\in G_i\). At \(\mu^-\), \(\mathcal R_T\ge\Delta N_i(T)\); at \(\mu^+\), every arm other than \(i\) has gap at least \(\Delta\), so \(\mathcal R_T\ge\Delta(T-N_i(T))\). As in \cref{app:lower}, Markov's inequality shows that the critical count \(N_i^c(u)\) of \eqref{eq:critical-main}, defined with the endpoints \(\mu^\mp\), exists, and the proof of \cref{lem:anchor-main} gives \begin{equation}\label{eq:endpoint-tail}\mathbb P_{\mu^-,u}\bigl(N_i(T)\ge N_i^c(u)-1\bigr)>\frac14.\end{equation} Moreover \(N_i^c(u)\ge2\): by \cref{lem:prefix}, \(\{N_i(T)\ge1\}\) does not depend on the mean of arm \(i\), so it cannot have probability at most \(1/4\) at \(\mu^-\) and at least \(3/4\) at \(\mu^+\).

Write \(N=N_i^c(u)\) and \(q(\lambda)=\mathbb P_{\mu^\lambda,u}(N_i(T)\ge N)\). By \cref{lem:prefix}, this event is determined by the first \(N-1\) rewards of arm \(i\) and the rewards of the other arms, whose law does not depend on \(\lambda\). \Cref{lem:score} with \(S=\{i\}\) gives \(|q'(\lambda)|\le(8/\sqrt{15})\sqrt{(N-1)\,q(1-q)}\). Let \(\Psi(x)=\int_{1/2}^x\sqrt{t(1-t)}\,dt\). By \eqref{eq:event-disagree}, \[\Bigl|\frac{d}{d\lambda}\Psi(q(\lambda))\Bigr|\le\frac{8}{\sqrt{15}}\sqrt{N-1}\,q(1-q)\le\frac{4}{\sqrt{15}}\sqrt{N-1}\,D_u(\mu^\lambda).\] Since \(q(-\Delta)\le1/4\), \(q(\Delta)\ge3/4\), \(\Psi\) is increasing, and \(t(1-t)\ge3/16\) on \([1/4,3/4]\), \[\int_{-\Delta}^{\Delta}D_u(\mu^\lambda)\,d\lambda\ge\frac{\sqrt{15}}{4\sqrt{N-1}}\bigl(\Psi(3/4)-\Psi(1/4)\bigr)\ge\frac{\sqrt{15}}{4\sqrt{N-1}}\cdot\frac{\sqrt3}{8}.\] Integrating over \(u\in G_i\), exchanging the order of integration, and using \(\mathbb E\,D_U(\mu^\lambda)\le\rho\) for every \(\lambda\) proves the claim with \(C_1=64/(3\sqrt5)\).
\end{proof}

\subsection{The Cube and a Smoothed Statistic}\label{app:worst-cube}
Fix \(0<\underline\Delta<\overline\Delta\) and \(\theta\) with \(\theta-\overline\Delta\ge3/8\) and \(\theta+\underline\Delta\le5/8\), and let \(Q=[\underline\Delta,\overline\Delta]^m\). For \(\boldsymbol\Delta=(\Delta_2,\ldots,\Delta_K)\in Q\), the instance \(\mu^{\boldsymbol\Delta}\) has \(\mu_1=\theta\) and \(\mu_i=\theta-\Delta_i\), so arm~1 is uniquely optimal and \(R(\mu^{\boldsymbol\Delta})=\sum_i\Delta_i\overline N_i(\boldsymbol\Delta)\), where \(\overline N_i(\boldsymbol\Delta)=\mathbb E_{\mu^{\boldsymbol\Delta}}N_i(T)\). For a seed \(u\) and an action sequence \(\tau\), let \(q_\tau(\boldsymbol\Delta,u)=\mathbb P_{\mu^{\boldsymbol\Delta},u}(a_{1:T}=\tau)\) and \(D_u(\boldsymbol\Delta)=D_u(\mu^{\boldsymbol\Delta})\), and write \(\partial_i=\partial/\partial\Delta_i\). By \cref{lem:score}, \begin{equation}\label{eq:trace-score}\sum_{i:\,n_i(\tau)>0}\frac{(\partial_iq_\tau)^2}{n_i(\tau)}\le\frac{64}{15}\,q_\tau(1-q_\tau),\qquad\partial_iq_\tau=0\text{ if }n_i(\tau)=0.\end{equation}

Let \(\phi(q)=0\) for \(q\le1/2\) and \(\phi(q)=(16/\pi)\int_{1/2}^q\sqrt{t(1-t)}\,dt\) for \(q>1/2\). Then \(\phi\) is Lipschitz and nondecreasing, concave on \([1/2,1]\), \(\phi(1)=1\), and \(\phi'(q)=(16/\pi)\sqrt{q(1-q)}\) on \((1/2,1)\). At most one action sequence has \(\phi(q_\tau)>0\). We also use \begin{equation}\label{eq:phi-props}\phi(q)\le2q,\qquad1-2D_u\le\sum_\tau\phi(q_\tau)\le1.\end{equation} The first holds because \(\phi(q)\le1<2q\) for \(q>1/2\). For the second, let \(q_*=\max_\tau q_\tau\): if \(q_*\le1/2\), then \(D_u\ge1-q_*\ge1/2\); otherwise concavity gives \(\phi(q_*)\ge2q_*-1\ge1-2D_u\).

For \(v>0\), define \[f_i(\boldsymbol\Delta,u)=\sum_\tau\frac{\phi(q_\tau(\boldsymbol\Delta,u))}{\sqrt{\max\{n_i(\tau),v\}}},\qquad F_i(\boldsymbol\Delta)=\mathbb E f_i(\boldsymbol\Delta,U),\qquad\Phi(\boldsymbol\Delta)=\mathbb E\sum_\tau\phi(q_\tau(\boldsymbol\Delta,U)).\]
Since at most one action sequence has \(\phi(q_\tau)>0\), \(f_i\) is a smoothed inverse square root of the number of pulls of arm \(i\) along the most likely action sequence; this is the statistic described in \cref{sec:lower-worst}.

\begin{lemma}[Faces]\label{lem:face}
Let \(\boldsymbol\Delta\in Q\) with \(\Delta_i=\underline\Delta\), let \(\mu^{\boldsymbol\Delta,i,+}\) raise arm \(i\) to \(\theta+\underline\Delta\), and put \(\kappa_i(\boldsymbol\Delta)=8\bigl(R(\mu^{\boldsymbol\Delta})+R(\mu^{\boldsymbol\Delta,i,+})\bigr)/(T\underline\Delta)\). Then \[F_i(\boldsymbol\Delta)\le C_1\rho\underline\Delta+\frac{\kappa_i(\boldsymbol\Delta)+3\rho}{\sqrt v}.\]
\end{lemma}
\begin{proof}
The instance \(\mu^{\boldsymbol\Delta}\) is the endpoint \(\lambda=-\underline\Delta\) of the family of \cref{lem:endpoint} that moves arm \(i\), with \(\Delta=\underline\Delta\); the other arms have means at most \(\theta-\underline\Delta\). Let \(G_i\) and \(N_i^c\) be as there, so \(\mathbb P(U\notin G_i)\le\kappa_i\). For \(u\notin G_i\), \(f_i\le1/\sqrt v\). For \(u\in G_i\), let \(p_u>1/4\) be as in \eqref{eq:endpoint-tail}, and let \(\tau\) be the sequence with \(q=q_\tau>1/2\), if any. If \(n_i(\tau)\ge N_i^c(u)-1\), then \(f_i\le(N_i^c(u)-1)^{-1/2}\). Otherwise \(\tau\) lies in \(\{N_i(T)<N_i^c(u)-1\}\), so \(q\le1-p_u<3/4\). Then \(q(1-q)\ge3/16\), so \(\phi(q)\le1\le(16/3)\,q(1-q)\le(8/3)D_u\) by \eqref{eq:event-disagree}, and \(f_i\le3D_u/\sqrt v\). Averaging over seeds and using \cref{lem:endpoint} and \(\mathbb E\,D_U\le\rho\) proves the claim.
\end{proof}

\begin{lemma}[Interior]\label{lem:interior}
If \(\rho\le1/4\), then \(F_i(\boldsymbol\Delta)\ge1\big/\bigl(4\sqrt{\overline N_i(\boldsymbol\Delta)+v}\bigr)\) for every \(\boldsymbol\Delta\in Q\). Consequently, \[\mathbb E_Q\sum_iF_i\ge\frac{\bigl(\mathbb E_Q\sum_i\Delta_i^{1/3}\bigr)^{3/2}}{4\sqrt{\mathbb E_QR(\mu^{\boldsymbol\Delta})+v\,\mathbb E_Q\sum_i\Delta_i}},\] where \(\mathbb E_Q\) is the uniform average over \(Q\).
\end{lemma}
\begin{proof}
Averaging the second inequality of \eqref{eq:phi-props} gives \(1/2\le1-2\rho\le\Phi\le1\). Jensen's inequality for \(x\mapsto x^{-1/2}\), under the probability weights \(\phi(q_\tau(\boldsymbol\Delta,u))/\Phi\) on seed--sequence pairs, gives \(F_i\ge\Phi^{3/2}\big/\bigl(\mathbb E\sum_\tau\phi(q_\tau)\max\{n_i(\tau),v\}\bigr)^{1/2}\). By \eqref{eq:phi-props} and \(\Phi\le1\), the denominator squared is at most \(2\,\mathbb E\sum_\tau q_\tau n_i(\tau)+v\le2(\overline N_i+v)\), and \((1/2)^{3/2}/\sqrt2=1/4\). For the second claim, put \(Z_i=\overline N_i+v\). H\"older's inequality on the product of the uniform measure on \(Q\) and the counting measure on arms gives \(\mathbb E_Q\sum_i\Delta_i^{1/3}\le\bigl(\mathbb E_Q\sum_iZ_i^{-1/2}\bigr)^{2/3}\bigl(\mathbb E_Q\sum_i\Delta_iZ_i\bigr)^{1/3}\), and \(\sum_i\Delta_iZ_i=R(\mu^{\boldsymbol\Delta})+v\sum_i\Delta_i\).
\end{proof}

\begin{lemma}[Derivatives]\label{lem:derivative}
Each \(F_i\) is Lipschitz in every coordinate, and there is a universal constant \(C_3\) such that, for almost every \(\boldsymbol\Delta\in Q\) and all weights \(|w_i|\le1\), \[\Bigl|\sum_iw_i\,\partial_iF_i(\boldsymbol\Delta)\Bigr|\le C_3\,\rho\sqrt m.\]
\end{lemma}
\begin{proof}
Fix a seed. Since each \(q_\tau\) is a polynomial and \(\phi\) is Lipschitz, \(f_i\) is Lipschitz on coordinate lines and the chain rule holds almost everywhere; on the level set \(\{q_\tau=1/2\}\), the derivative of \(q_\tau\) vanishes almost everywhere. The derivatives of the functions \(f_i\) vanish unless a unique sequence \(\tau\) has \(q=q_\tau>1/2\), in which case \(\partial_if_i=\phi'(q)\,\partial_iq/\sqrt{\max\{n_i(\tau),v\}}\). By Cauchy--Schwarz, \(\sum_iw_i^2n_i(\tau)/\max\{n_i(\tau),v\}\le m\), \eqref{eq:trace-score}, and \eqref{eq:event-disagree}, \[\Bigl|\sum_iw_i\,\partial_if_i\Bigr|\le\frac{16}{\pi}\sqrt{q(1-q)}\,\sqrt m\,\sqrt{\frac{64}{15}\,q(1-q)}=\frac{128}{\pi\sqrt{15}}\sqrt m\,q(1-q)\le C_3\sqrt m\,D_u(\boldsymbol\Delta)\] with \(C_3=64/(\pi\sqrt{15})\). The same computation gives \(|\partial_if_i|\le C\) and \(|\partial_jf_i|\le C\sqrt{T/v}\) for \(j\ne i\), uniformly in the seed. Hence \(F_i\) is Lipschitz in every coordinate and, by Fubini's theorem, \(\partial_iF_i=\mathbb E\,\partial_if_i(\cdot,U)\) almost everywhere. Averaging the display and using \(\mathbb E\,D_U(\boldsymbol\Delta)\le\rho\) proves the claim, simultaneously for all weights.
\end{proof}

\subsection{Combining the Bounds on a Cube}\label{app:worst-final}
Set \[z=\frac{1}{2\sqrt m},\qquad\overline\Delta=\frac{1}{4(1+z)},\qquad\underline\Delta=z\,\overline\Delta,\qquad\theta=\frac38+\overline\Delta,\qquad v=\frac{m}{\gamma\rho^2\overline\Delta^2},\] where \(\gamma\ge1\) is a universal constant chosen below. Then \(\underline\Delta+\overline\Delta=1/4\), so \(\theta-\overline\Delta=3/8\) and \(\theta+\underline\Delta=5/8\). Since \(m\ge1\), we have \(z\le1/2\), hence \(\overline\Delta\ge1/6\) and \(\overline\Delta-\underline\Delta\ge\overline\Delta/2\); moreover \(\log(1/z)\le\log(m+1)\) because \(2\sqrt m\le m+1\). Let \(S_Q=\mathbb E_Q\sum_iF_i\), and let \(S_\partial=\sum_i\mathbb E_{Q_i}F_i\), where \(\mathbb E_{Q_i}\) averages the other coordinates uniformly on the face \(\Delta_i=\underline\Delta\).

\paragraph{Faces.} On the face \(\Delta_i=\underline\Delta\), raising arm \(i\) gives arm~1 the gap \(\underline\Delta\) and increases every other gap, so both \(H_1(\mu^{\boldsymbol\Delta})\) and \(H_1(\mu^{\boldsymbol\Delta,i,+})\) are at most \(1/\underline\Delta+\sum_{j\ne i}1/\Delta_j\). The face average of \(\sum_{j\ne i}1/\Delta_j\) is \((m-1)\log(1/z)/(\overline\Delta-\underline\Delta)\le12m\log(m+1)\), and \(1/\underline\Delta=2\sqrt m/\overline\Delta\le12\sqrt m\le24\,m\log(m+1)\). By \eqref{eq:worst-hyp} and \(\rho^2T\ge m^{5/2}/c\), \[\mathbb E_{Q_i}\kappa_i\le\frac{16B}{\rho^2T\underline\Delta}\cdot36\,m\log(m+1)\le\frac{16\,c\,m}{\log(m+1)}\cdot\frac{12\,c\sqrt m}{m^{5/2}}\cdot36\,m\log(m+1)=C_4c^2\] for a universal constant \(C_4\). Averaging \cref{lem:face} over each face and summing, with \(m\underline\Delta=\overline\Delta\sqrt m/2\) and \(m/\sqrt v=\sqrt\gamma\,\rho\overline\Delta\sqrt m\), \begin{equation}\label{eq:S-boundary}S_\partial\le\rho\overline\Delta\sqrt m\,\Bigl(\frac{C_1}{2}+\sqrt\gamma\bigl(C_4c^2+3\rho\bigr)\Bigr).\end{equation}

\paragraph{Interior.} By \eqref{eq:worst-hyp}, \(\mathbb E_QR(\mu^{\boldsymbol\Delta})\le(B/\rho^2)\,m\log(1/z)/(\overline\Delta-\underline\Delta)\le2cm^2/(\rho^2\overline\Delta)\), and \(v\,\mathbb E_Q\sum_i\Delta_i\le vm\overline\Delta=m^2/(\gamma\rho^2\overline\Delta)\). For \(\Delta_i\) uniform on \([z\overline\Delta,\overline\Delta]\), \(\mathbb E\Delta_i^{1/3}=\frac34\overline\Delta^{1/3}(1-z^{4/3})/(1-z)\ge\frac34\overline\Delta^{1/3}\), since \(z^{4/3}\le z\). Since \(\rho\le c\le1/4\) and \((3/4)^{3/2}\ge1/2\), \cref{lem:interior} gives \begin{equation}\label{eq:S-interior}S_Q\ge\frac{\rho\overline\Delta\sqrt m}{8\sqrt{2c+1/\gamma}}.\end{equation}

\paragraph{Integration by parts.} Let \(w(x)=(\overline\Delta-x)/(\overline\Delta-\underline\Delta)\), so \(w(\underline\Delta)=1\), \(w(\overline\Delta)=0\), and \(0\le w\le1\). Since \(F_i\) is absolutely continuous in \(\Delta_i\), integrating by parts in each coordinate and applying \cref{lem:derivative} with \(w_i=w(\Delta_i)\) gives \[\frac{S_Q-S_\partial}{\overline\Delta-\underline\Delta}=\mathbb E_Q\sum_iw(\Delta_i)\,\partial_iF_i(\boldsymbol\Delta)\le C_3\rho\sqrt m,\] so \(S_Q-S_\partial\le C_3\rho\overline\Delta\sqrt m\). Together with \eqref{eq:S-boundary} and \eqref{eq:S-interior}, \begin{equation}\label{eq:worst-final}\frac{1}{8\sqrt{2c+1/\gamma}}\le\frac{C_1}{2}+C_3+\sqrt\gamma\bigl(C_4c^2+3c\bigr),\end{equation} using \(\rho\le c\).

\paragraph{Choice of constants.} Choose \(\gamma\ge1\) so large that \(C_1/2+C_3\le\sqrt\gamma/32\), and then \(c\le1/(4\gamma)\) so small that \(C_4c^2+3c\le1/48\). The right side of \eqref{eq:worst-final} is then at most \(\sqrt\gamma/32+\sqrt\gamma/48<\sqrt\gamma/16\), while \(2c+1/\gamma\le3/(2\gamma)\) makes the left side at least \(\sqrt\gamma/(8\sqrt{3/2})>\sqrt\gamma/10\). This contradiction shows that \eqref{eq:worst-hyp} fails, so some \(\mu\in\mathcal M_K\) satisfies \(R(\mu)>B\rho^{-2}H_1(\mu)=c\,(K-1)H_1(\mu)/(\rho^2\log K)\).
\section{Complete Analysis of Joint Elimination}\label{app:upper}
This appendix proves \cref{thm:upper}. The estimator in \cref{thm:primitive} is the sole external statistical input. All constants denoted by \(C\) below are universal and may change between displays.

\subsection{Fresh Observations at Adaptive Phase Boundaries}
We first record why the statistical primitive can be applied after an adaptive history. Condition on all observed rewards, actions, and previously used phase seeds before a reached phase. The active set and the number of observations already used from each arm are then fixed. Unobserved entries of the independent reward stacks retain their original product law. This follows directly by partitioning over the finitely many possible past pull-count vectors: each realized history is measurable with respect to the corresponding observed prefixes and used seeds, and does not inspect any remaining entry. The same statement holds jointly for two executions on independent stacks, even after conditioning on equality of their past estimator outputs. That equality is determined by the conditioned past. Future phase seeds are independent of this past and of all reward stacks.

Consequently, if both executions enter a phase with the same active set \(\mathcal A\), their fresh sweep vectors are independent samples from the same distribution \(\bigotimes_{i\in \mathcal A}\nu_i\). This conclusion conditions on previous seeds, not on the entire master seed: the seed of the new estimator call must remain random.

\subsection{Exact Equality of the Action Traces}
Let \(\mathcal E_p\) be the event that the two executions have identical action prefixes up to the start of phase \(p\), and that all estimator outputs in earlier completed phases agree. Set \(\mathcal E_0\) to the certain event. If both executions terminate with identical traces, regard them as coupled in all subsequent phases.

\begin{lemma}[Conditional phase coupling]\label{lem:coupling}
For every \(p=0,\ldots,P-1\), \[\mathbb P(\mathcal E_p\cap\mathcal E_{p+1}^{\mathrm c})\le\eta.\]
\end{lemma}
\begin{proof}
On \(\mathcal E_p\), condition on the two complete pre-phase histories, including the seeds already used. Equal previous outputs imply equal active sets. Phase lengths are deterministic functions of phase index and active-set size, so start times and remaining horizons also coincide. If no rounds remain, both runs stop. If the active set is a singleton, both exploit the same arm. If a complete phase does not fit, both execute the same prefix of the same increasing-index sweep schedule. None of these cases can cause a disagreement.

Otherwise, both runs collect \(n_p\) complete sweeps on a fixed active set \(\mathcal A_p\). By the preceding fresh-observation argument, the datasets are conditionally independent with the same product law. Their common phase seed \(U_p\) is independent of the conditioned histories and the new data. \Cref{thm:primitive} therefore bounds the conditional probability of unequal vector outputs by \(\eta\). When the outputs agree, the deterministic retention rule produces the same next active set. Averaging over the histories proves the claim.
\end{proof}

An action disagreement requires an earlier unequal estimator output; unequal outputs that happen to lead to the same actions are harmless. Thus a union bound for the first loss of coupling gives \[\mathbb P\bigl(a_{1:T}^{(1)}\ne a_{1:T}^{(2)}\bigr)\le\sum_{p=0}^{P-1}\mathbb P(\mathcal E_p\cap\mathcal E_{p+1}^{\mathrm c})\le P\eta=\rho.\] This proves replication, including on instances with tied means. The active set is always nonempty because every maximizer of the estimated coordinates is retained.

\subsection{Accuracy and Survival}
For a completed estimator call in phase \(p\), let \[G_p=\Bigl\{\max_{i\in \mathcal A_p}|\widetilde\mu_{p,i}-\mu_i|\le\gamma_p\Bigr\}.\] If that phase does not call the estimator, let \(G_p\) hold automatically. Put \(G=\bigcap_{p=0}^{P-1}G_p\).

\begin{lemma}[Accuracy for adaptive active sets]\label{lem:accuracy}
The event \(G\) satisfies \(\mathbb P(G^{\mathrm c})\le P\delta\le1/(4T)\).
\end{lemma}
\begin{proof}
Condition on a single execution's complete pre-phase history and used seeds. If an estimator is called, its fresh vectors have a fixed product distribution with covariance matrix \(\preceq I_{|\mathcal A_p|}/4\), and its seed is independent. The accuracy part of \cref{thm:primitive} gives conditional failure probability at most \(\delta\). Taking expectations and a union bound over at most \(P\) calls proves the result. Whether a call fits in the horizon is already determined by the pre-phase history, so this conditioning does not select favorable current data.
\end{proof}

For the deterministic regret arguments, fix an outcome in \(G\) and an instance with a unique optimal arm, arm~1.

\begin{lemma}[Survival and elimination]\label{lem:elimination}
Arm~1 belongs to every active set. An arm in \(\mathcal A_p\) with gap \(\Delta_i>5r_p/4\) is eliminated after phase \(p\) if that phase completes. At the start of every reached sampling phase, \begin{equation}\label{eq:active-gap}\Delta_i\le\frac52r_p\quad(i\in \mathcal A_p),\qquad S_p:=\sum_{i\in \mathcal A_p}\Delta_i\le\frac52m_pr_p,\qquad m_p:=|\mathcal A_p|.\end{equation}
\end{lemma}
\begin{proof}
Suppose arm~1 is active in a completed phase. Accuracy implies \[\max_{j\in \mathcal A_p}\widetilde\mu_{p,j}-\widetilde\mu_{p,1}\le2\gamma_p=r_p/4<r_p,\] so it survives. Induction starts at \(\mathcal A_0=[K]\). Conversely, for any active arm, \[\max_{j\in \mathcal A_p}\widetilde\mu_{p,j}-\widetilde\mu_{p,i}\ge\widetilde\mu_{p,1}-\widetilde\mu_{p,i}\ge\Delta_i-2\gamma_p=\Delta_i-r_p/4.\] If \(\Delta_i>5r_p/4\), this exceeds \(r_p\), so the arm is removed. An arm reaching phase \(p\ge1\) therefore has gap at most \(5r_{p-1}/4=5r_p/2\). In phase zero every gap is at most one, which is at most \(5r_0/2\). Summing gives \eqref{eq:active-gap}.
\end{proof}

\subsection{Phase Regret and Rank Accounting}
As in \cref{sec:upper-analysis}, let \[L=\log\!\left(\frac{C_0KTP}{\rho}\right),\qquad H=\frac{P^2L^3}{\rho^2}.\] Since \[\delta^{-1}=\max\left\{\frac{2P}{c_{\mathrm{ME}}\rho},4TP\right\}\le C_1\frac{TP}{\rho},\] we may choose \(C_0\) so that \(\log(em/\delta)\le L\) for every \(m\le K\). Moreover, \(P\le5\log T\) and \(L\le C\log(KT/\rho)\) for \(T\ge2\) and \(\rho\le1/2\), so \begin{equation}\label{eq:H-bound}H\le C\,\frac{\log^2T\,\log^3(KT/\rho)}{\rho^2}.\end{equation} Hence \begin{equation}\label{eq:np-bound}n_p\le1+\frac{64C_{\mathrm{ME}}m_pP^2L^3}{\rho^2r_p^2}\le C_2H\frac{m_p}{r_p^2}.\end{equation} The last inequality absorbs the ceiling because \(Hm_p/r_p^2\ge1\).

Let \(\mathcal R_p\) be the regret from phase \(p\)'s sampling pulls. A completed phase pulls each active arm exactly \(n_p\) times; a truncated phase pulls each at most \(n_p\) times. Using \eqref{eq:np-bound} and \eqref{eq:active-gap}, in both cases, \begin{equation}\label{eq:phase-regret}\mathcal R_p\le n_pS_p\le C_3H\frac{m_p^2}{r_p}.\end{equation} Here \(n_pS_p\) counts ordinary pulls: each of the \(n_p\) sweeps pulls every active arm once.

For \(M(x)=|\{i:\Delta_i\le x\}|\), \cref{lem:elimination} gives \(m_p\le M(5r_p/2)\). Sampling occurs only for \(m_p\ge2\), and then \[m_p^2\le\frac43(m_p^2-1)\le\frac43\bigl(M(5r_p/2)^2-1\bigr).\] For every \(x\ge0\), the unique best arm is counted in \(M(x)\). If \(M(x)=q\), then \(\sum_{j=2}^q(2j-1)=q^2-1\), proving \eqref{eq:rank-identity-main}, including tied suboptimal gaps. Therefore \begin{equation}\label{eq:rank-sum}\sum_{p:\text{sampled}}\mathcal R_p\le C_4H\sum_{p=0}^{P-1}\frac{M(5r_p/2)^2-1}{r_p}=C_4H\sum_{j=2}^K(2j-1)\sum_{\substack{0\le p<P\\\Delta_{(j)}\le5r_p/2}}\frac1{r_p}.\end{equation} For any \(d>0\), since \(r_p=2^{-p}\), \begin{equation}\label{eq:geometric}\sum_{\substack{p\ge0\\d\le5r_p/2}}\frac1{r_p}=\sum_{\substack{p\ge0\\2^p\le5/(2d)}}2^p\le\frac5d.\end{equation} An empty sum is zero. Substituting into \eqref{eq:rank-sum} yields \begin{equation}\label{eq:sampling-total}\sum_{p:\text{sampled}}\mathcal R_p\le C_5H\sum_{j=2}^K\frac{j}{\Delta_{(j)}}.\end{equation}

\subsection{Exploitation, Failures, and the Expected Bound}
There are three termination cases. If the active set becomes a singleton, it is the best arm on \(G\), and exploitation has zero regret. If the horizon ends within a sampling phase, \eqref{eq:sampling-total} already counts every remaining pull. If all \(P\) phases complete, every retained arm has gap at most \[\frac54r_{P-1}=\frac54\,2^{-\lceil\log_2T\rceil}\le\frac5{4T}.\] The final exploitation block then contributes at most \(5/4\). Thus on \(G\), \[\mathcal R_T\le C_5H\sum_{j=2}^K\frac{j}{\Delta_{(j)}}+\frac54.\] On its complement, bounded rewards give the deterministic bound \(\mathcal R_T\le T\). By \cref{lem:accuracy}, \(\mathbb E[\mathcal R_T\mathbf 1_{G^{\mathrm c}}]\le1/4\). Taking expectations and using \eqref{eq:H-bound} proves \cref{thm:upper}, with additive constant \(3/2\), enlarged to two in its statement. The inequality \(H_{\mathrm J}\le KH_1\) is immediate from \(j\le K\).
\section{Proofs for the Tightness Comparisons}\label{app:regimes}
We give the calculations behind the two matching regimes of \cref{sec:regimes}.

\subsection{Comparable Gaps}
For \(\Delta_i\in[\Delta,C_\Delta\Delta]\), we have

\[\frac{K-1}{C_\Delta\Delta}\le H_1\le\frac{K-1}{\Delta},\qquad\frac{K-1}{C_\Delta^2\Delta}\le H_{\mathrm E}\le\frac{C_\Delta(K-1)}{\Delta}\]
\[\frac{K(K+1)/2-1}{C_\Delta\Delta}\le H_{\mathrm J}\le\frac{K(K+1)/2-1}{\Delta}.\] Every member of \(\mathcal F_\Delta\) has smallest gap \(\Delta\) and largest gap at most \(2\Delta\). Thus REC satisfies, uniformly over this family, \[R_{\mathrm{REC},T}(\mu)\le\min\Bigl\{2T\Delta,\,C\frac{K-1}{\Delta}\Bigl(\log T+\frac{\log(K\log T/\rho)}{\rho^2}\Bigr)\Bigr\}.\] Together with \cref{thm:lower}, this proves \eqref{eq:comparable-match} with logarithmic factors suppressed. The statement is a familywise minimax comparison: the hard member of \(\mathcal F_\Delta\) may depend on the algorithm.

Two continuity facts make this comparison valid even if the guarantees of REC are stated only for instances with distinct means: the anchor of \(\mathcal F_\Delta\) has \(K-1\) tied suboptimal arms, and \eqref{eq:comparable-match} requires replicability on all Bernoulli instances. First, fix \(T\) and let \(q_\tau(\mu,u)\) be the probability of action sequence \(\tau\) given seed \(u\). For each \(u\), this is a polynomial in the Bernoulli means, since it is a sum over finitely many reward histories. By conditional independence given the shared seed, the agreement probability is \(\mathbb{E}_U[\sum_{\tau\in[K]^T}q_\tau(\mu,U)^2]\). The sum is bounded by one, so dominated convergence gives continuity in \(\mu\). Since vectors with distinct means are dense in \([0,1]^K\), agreement has probability at least \(1-\rho\) on every Bernoulli instance, including those with ties for the best arm. Second, each member of \(\mathcal F_\Delta\) has a positive gap between the best and second-best arms. Both finite-horizon expected regret and the REC regret bound are continuous at each such instance, so the regret guarantee extends to ties among suboptimal arms.

\subsection{An Isolated Near-Optimal Pair}
We prove \cref{prop:near}. On the anchor, the expressions \eqref{eq:twolevel} follow by summing the ranks \(j=3,\ldots,K\).

\paragraph{Upper bound.} When arm~2 is raised, the ordered positive gaps are \(\varepsilon,D+\varepsilon,\ldots,D+\varepsilon\), so \[H_{\mathrm J}(\mu^{2,+})=\frac2\varepsilon+\frac{K(K+1)/2-3}{D+\varepsilon}\le\frac2\varepsilon+\frac{K^2}{D}.\] The same bound holds at the anchor. When an arm \(i\ge3\) is raised, the positive gaps are \(D\) for arm~1, \(D+\varepsilon\) for arm~2, and \(2D\) for the other \(K-3\) arms, so \(H_{\mathrm J}(\mu^{i,+})\le D^{-1}\sum_{j=2}^Kj\le K^2/D\). Since \(\varepsilon\le D/K^2\), every member of \(\mathcal F_{\varepsilon,D}\) satisfies \(H_{\mathrm J}\le3/\varepsilon\), and \cref{thm:upper} gives the upper bound.

\paragraph{Lower bound.} Fix an algorithm that is \(\rho\)-replicable on all Bernoulli instances. We run the argument of \cref{app:lower} for arm~2 alone, with \(\varepsilon\) in place of \(\Delta\) and the instances \(\mu^{2,\lambda}\), \(\lambda\in[-\varepsilon,\varepsilon]\), in which arm~2 has mean \(1/2+\lambda\) and every other arm keeps its anchor mean. All means lie in \([3/8,5/8]\) because \(D\le1/8\). At the anchor \(\mathcal R_T\ge\varepsilon N_2(T)\). At \(\mu^{2,+}\), arm~2 is uniquely optimal and every other gap is at least \(\varepsilon\), so \(\mathcal R_T\ge\varepsilon(T-N_2(T))\). These are the only properties of the endpoints used in \cref{app:lower}, and the reward laws of the other arms do not depend on \(\lambda\), so \cref{lem:prefix,lem:local,lem:anchor-main} hold for arm~2 with the same proofs. If one of the two good-seed sets has probability at most \(3/4\), the corresponding endpoint has regret at least \(T\varepsilon/32\ge1/(32\rho^2\varepsilon)\) by the horizon condition. Otherwise, the argument of \cref{app:lower} gives \(\mathbb E_{\mu^-}N_2(T)\ge c_0/(\rho^2\varepsilon^2)\), and hence \(R_{A,T}(\mu^-)\ge\varepsilon\,\mathbb E_{\mu^-}N_2(T)\ge c_0/(\rho^2\varepsilon)\). In both cases some member of \(\mathcal F_{\varepsilon,D}\) has regret at least \(\min\{1/32,c_0\}/(\rho^2\varepsilon)\). Taking the infimum over algorithms proves the lower bound.

\paragraph{Comparison with existing bounds.} At the anchor, \(H_1=\Theta(1/\varepsilon)\), \(H_{\mathrm J}=\Theta(1/\varepsilon)\), and \(H_{\mathrm E}=\Theta(KD/\varepsilon^2)\). Under \(\varepsilon\le D/K^2\), the smaller of \(H_{\mathrm E}\) and \(K^2H_1\) is of order \(K^2/\varepsilon\).

\end{document}